%% file: main.tex
\documentclass{article}
\usepackage[T1]{fontenc}
\usepackage[preprint]{colm2025_conference} 
\usepackage{xcolor,colortbl}
\usepackage{hyperref}
\hypersetup{hidelinks}
\usepackage[margin=1.25in]{geometry}
\usepackage{graphicx}
\usepackage{float}
\usepackage{amsmath}
\usepackage{amsfonts}
\usepackage{wrapfig}
\usepackage{amssymb}
\usepackage{adjustbox}
\usepackage{enumitem}
\usepackage{booktabs}
\usepackage{wrapfig}
\usepackage{needspace}
\usepackage{placeins}
\usepackage{amsthm}
\usepackage[ruled,linesnumbered,noresetcount]{algorithm2e}
\usepackage{mathtools}
\usepackage{csquotes}
\usepackage{array}
\usepackage{url,eucal}
\usepackage{tabularx}
\usepackage{xltabular}
\usepackage{makecell}
\usepackage{xspace}
\usepackage{multirow}

\theoremstyle{definition}

\newcommand{\vlapolicy}{\pi_{\mathrm{VLA}}}
\newcommand{\intpolicy}{\pi_{\mathrm{int}}}

\newcommand{\reportpanel}[3]{%
  \begingroup\setlength{\fboxsep}{4pt}%
  \fcolorbox{black!18}{black!3}{%
    \parbox[c][#1][c]{\dimexpr\linewidth-2\fboxsep-2\fboxrule\relax}{%
      \centering\small\textbf{#2}\\[5pt]{\footnotesize\color{black!50}#3}}}%
  \endgroup}
\newcommand{\scenepanel}[2]{%
  \begin{minipage}[t]{0.32\linewidth}\centering
  \IfFileExists{figures/realworld_scene_#1.pdf}{%
    \includegraphics[width=\linewidth,height=27mm,keepaspectratio]{figures/realworld_scene_#1.pdf}\\[-1pt]
    {\small #2}%
  }{\reportpanel{29mm}{#2}{Scene image pending}}%
  \end{minipage}}

\usepackage{cleveref}
\DeclareRobustCommand{\reportref}[3][]{\mbox{\hyperref[#3]{#2~\ref*{#3}#1}}}
\usepackage{etoolbox}
\fancypagestyle{firstpagefancy}{%
  \fancyhf{}
  \fancyhead[L]{\raisebox{-0.15\height}{\includegraphics[height=1.2\baselineskip]{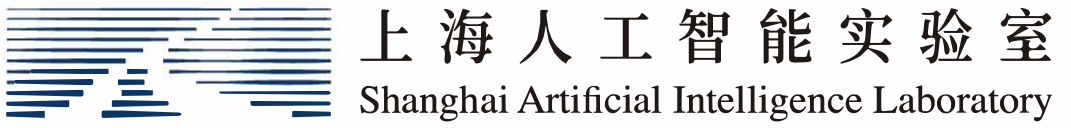}}}
  \fancyhead[R]{\raisebox{-0.15\height}{\includegraphics[height=1.2\baselineskip]{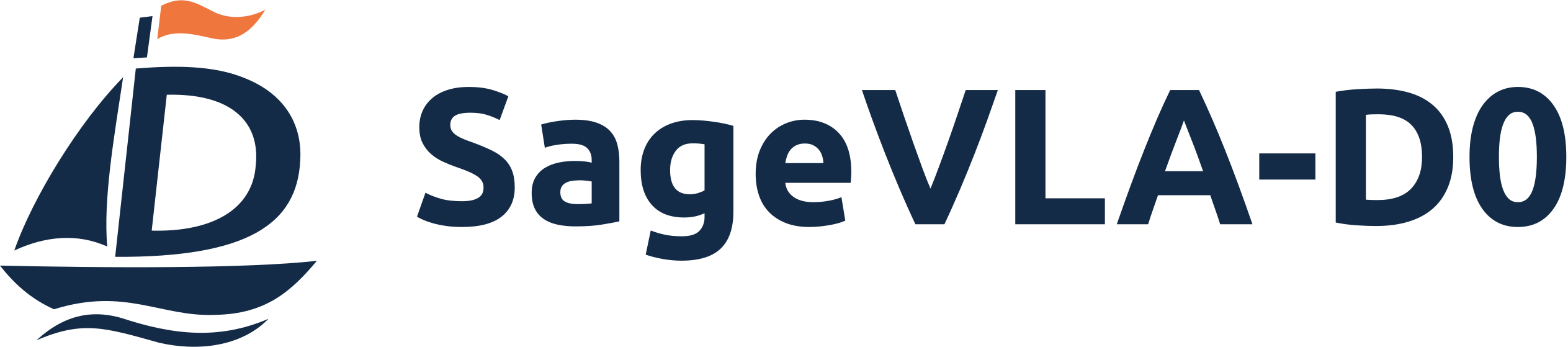}}}
  
  \fancyfoot{}
}

\title{\centering SageVLA-D0: A Dual-System Framework for High-Frequency Interaction-Aware Dexterous Manipulation}
\author{%
  \makebox[\dimexpr\textwidth-2\tabcolsep\relax][c]{Physical Intelligence Team, Shanghai AI Laboratory}\\[2pt]
  \makebox[\dimexpr\textwidth-2\tabcolsep\relax][c]{\small\normalfont Full author list in \hyperref[app:authors]{Contributors section}}}
\date{}
\hypersetup{pdftitle={SageVLA-D0: A Dual-System Framework for High-Frequency Interaction-Aware Dexterous Manipulation},pdfauthor={Weinan Zhang, Yangkun Zhu, Qiaojun Yu, Yifan Zhu, Chengyu Lin, Jiaqi Quan, Zilong Xie, Tutian Tang, Wensi Huang, Yang Li, Minghao Liu, Jinda Du, Xingyu Ji, Haoxiang Ma, Junhao Cai, Xiaoxu Xu, Yao Mu, Yuan Xie, Fengming Shi, Jinhui Ye, Shiquan Wang}}

\begin{document}
\maketitle
\input{sections/d0r_01_introduction}

\input{sections/d0r_02_framework}
\input{sections/d0r_05_deployment}
\input{sections/d0r_04_training}
\input{sections/d0r_03_data}
\input{sections/d0r_06_experiments}
\input{sections/d0r_07_related}
\input{sections/d0r_08_discussion}
\input{sections/d0r_09_conclusion}

% \section*{LLM Usage Statement}
% OpenAI Codex and Google Gemini assisted with manuscript preparation and internal review. OpenAI Codex also checked citations and LaTeX sources and assisted with earlier diagram labeling. The authors are responsible for the scientific claims, experimental results, and final text.

\section{Contributors}
\label{app:authors}
\noindent\textbf{Project Lead}\enspace Weinan~Zhang\par
\noindent\textbf{Research Area Leads}\enspace Shiquan~Wang, Cewu~Lu\par
\noindent\textbf{Technical Leads}\enspace Yangkun~Zhu, Qiaojun~Yu\par
\noindent\textbf{Core Contributors}\enspace Yifan~Zhu, Chengyu~Lin, Jiaqi~Quan, Zilong~Xie, Wensi~Huang, Yang~Li, Minghao~Liu, Jinda~Du, Xingyu~Ji, Yao~Mu, Tutian~Tang\par
\noindent\textbf{Other Contributors}\enspace Haoxiang~Ma, Junhao~Cai, Dong Wei, Guixing Chen, Xiaoxu~Xu, Yuan~Xie, Fengming~Shi, Wenqiang Xu, Xueyue Zhu, Yifu Yuan, Ce Hao, Jinhui~Ye\par

\clearpage
\setlength{\bibsep}{1pt plus 1pt}
\bibliographystyle{plainnat}
\bibliography{references}
\clearpage
\appendix
\input{sections/d0r_10_architecture}
\input{sections/d0r_11_hardware}
\input{sections/d0r_12_simulation}

\input{sections/d0r_curation_rules}
\end{document}

%% file: sections/d0r_01_introduction.tex
\begin{figure}[!htbp]
\centering
{\small\href{https://sage-physicalai.github.io/SageVLA-D0/}{\textcolor{blue!70!black}{Homepage}}\par}
\smallskip
\includegraphics[width=\linewidth]{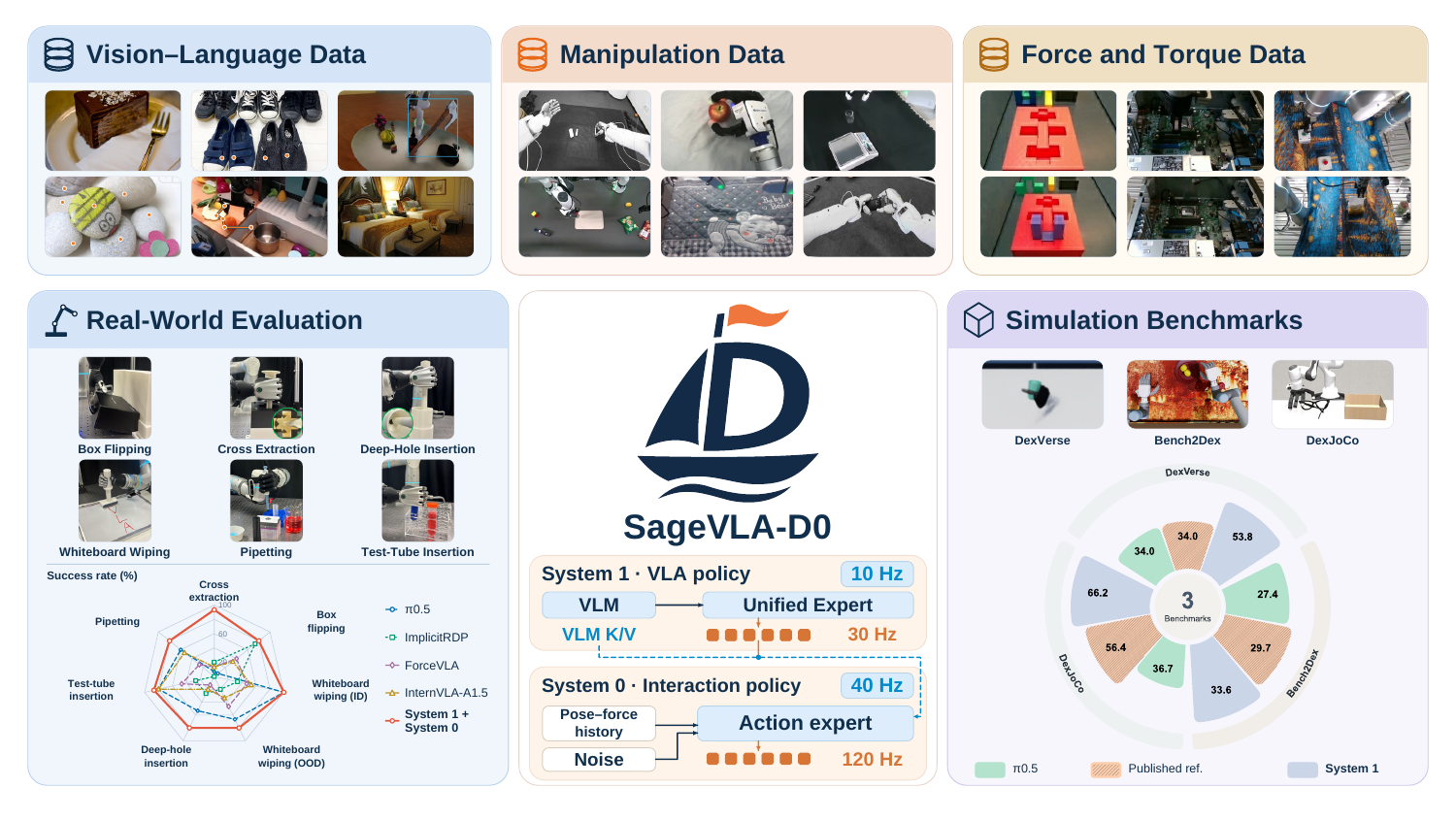}
\caption{\textbf{Overview of SageVLA-D0.} Top: vision--language, manipulation, and force--torque training
data. Center: System~1 plans coordinated arm--hand actions at 10\,Hz, and System~0 refines the
arm trajectory at 40\,Hz. Left: real-world success rates across seven settings. Right:
standalone System~1 on three simulation benchmarks, each shown on its own scale.}
\label{fig:d0_overview}
\end{figure}
\FloatBarrier

\begin{abstract}
Generalist vision--language--action(VLA) policies can generate task-level plans, but dexterous manipulation requires adapting ongoing actions to changing contact conditions while preserving task intent. We present SageVLA-D0, an asynchronous dual-system framework that, to our knowledge, is the first VLA framework to couple a generalist task-level planner with a dedicated high-frequency interaction expert pretrained on paired end-effector pose--wrench data. We adopt a two-stage pretraining paradigm: System~1 learns coordinated arm--hand planning from human and robot trajectories with vision--language data, followed by pose--wrench pretraining of System~0 with System~1 frozen. System~0 learns to predict future end-effector poses from pose--wrench histories, with future wrench prediction as auxiliary supervision. Hybrid guidance, combining cached vision--language context and System~1's predicted arm trajectory, is shared across pretraining and deployment. At deployment, System~1 plans at 10~Hz, while System~0 refines arm motion at 40~Hz using fresh physical feedback without repeated VLM inference.
We further develop a reusable agentic skill that enables GPT to profile VLA inference, optimize code, and validate numerical equivalence and GPU latency. On an NVIDIA RTX 5090, it achieves 4.29$\times$ and 5.6$\times$ single-module inference speedups for System~1 and System~0. In simulation, standalone System~1 achieves 66.18\% on DexJoCo, leading evaluated policies without tactile input, 53.79\% on the 19-task DexVerse benchmark, leading compared methods, and 33.6\% stable success on Bench2Dex. Across 6 real-world contact-rich dexterous manipulation tasks, the complete SageVLA-D0 system achieves 85.7\% mean success, exceeding System~1 alone by 40.0\%, $\pi_{0.5}$ by 32.38\%, and ForceVLA by 52.38\%.

\end{abstract}

\section{Introduction}
\label{sec:introduction}

Developing generalist manipulation policies for unstructured, human-centered environments requires robots to coordinate arm–hand actions while adapting to changing contact conditions during execution. Recent advances in vision–language–action (VLA) models have made substantial progress in general-purpose robotic manipulation by translating visual observations and language instructions into executable robot actions, enabling generalization across diverse tasks and embodiments~\citep{kim24openvla, black2025pi0, black2025pi05, gr00tn1_2025, yu2025forcevla, internvla_a15, zhang2026physical}. However, task-level action generation alone is insufficient for contact-rich dexterous manipulation. During insertion, extraction, and tool use, even small changes in alignment and contact conditions can require adjustments to ongoing motion. Robots must therefore use physical feedback to refine arm motion while preserving task-level intent and maintaining coordinated arm–hand execution~\citep{cui2025end, zhong2025dexgraspvla, li2026favla,niu2026trextactilereactivedexterousmanipulation}.

% However, in contact-rich dexterous manipulation, the actions required for successful execution often diverge from the initial task-level plan as contact conditions evolve, even though the task objective remains unchanged. Human grasping illustrates this distinction. An object's visible shape helps us anticipate how firmly to grasp it~\citep{jenmalm1997shape}. If the object begins to slip, we rapidly increase grip force to stabilize it~\citep{johansson1987touch}. Robots face a similar challenge in physical interaction. For example, a tightly fitted part may catch against its fixture as a robot pulls it upward. One possible response is to ease the load and reorient the part before resuming the pull.

During manipulation, rapidly changing contact conditions require robots to refine ongoing actions between task-level planning updates. Recent approaches incorporate force and tactile feedback into manipulation policies through different architectural designs. RDP combines low-frequency latent action generation with high-frequency tactile feedback for action refinement, while ImplicitRDP asynchronously integrates visual and force observations within a unified diffusion policy~\citep{xue2025reactive,chen2026implicitrdp}. ForceVLA and ForceVLA2 further incorporate force feedback into VLA architectures through force-aware expert fusion and hybrid force-position control~\citep{yu2025forcevla,li2026forcevla2}. More recent methods, including FAVLA, AT-VLA, and T-Rex, explore adaptive execution frequencies and dedicated tactile processing for responsive manipulation~\citep{li2026favla,li2026vla,niu2026trextactilereactivedexterousmanipulation}. Despite these advances, an important challenge remains in aligning high-frequency action corrections with task-level intent and ongoing motion. Physical feedback reveals local contact dynamics but does not independently determine how actions should be adjusted to achieve the task objective. Effective refinement therefore requires combining semantic context with an explicit, time-indexed interaction reference, allowing physical feedback to guide local corrections while preserving the intended task.

% During contact-rich manipulation, interaction forces can vary between successive task-level planning updates, requiring robots to adjust manipulation actions already in progress. Recent approaches have explored different ways to incorporate physical feedback into action generation. RDP bridges low-frequency planning and high-frequency action updates through a latent action representation~\citep{xue2025reactive}, while ImplicitRDP integrates asynchronous visual and force observations within a single policy~\citep{chen2026implicitrdp}. During execution, the appropriate response to a change in force also depends on what the robot was trying to do when contact occurred. What information from the task-level plan should guide these local corrections as new force measurements arrive?

To address this challenge, we present SageVLA-D0, an asynchronous dual-system framework for contact-rich dexterous manipulation (\reportref{Figure}{fig:d0_overview}). Its VLA policy (System~1) plans coordinated arm--hand actions at 10\,Hz and provides hybrid guidance to the interaction policy (System~0), comprising cached vision--language context and a predicted arm trajectory. The vision--language context conveys the semantic intent of the interaction, while the predicted trajectory provides an explicit, time-indexed reference for its execution. Between planning updates, System~0 combines this guidance with recent end-effector pose and wrist-wrench histories to refine arm execution at 40\,Hz, while the hand follows the System~1 plan. We adopt a two-stage pretraining paradigm: System~1 is first pretrained on human and robot manipulation data and then frozen, followed by System~0 pretraining on paired end-effector pose--wrench interaction sequences under the same hybrid guidance used during deployment. Our contributions are summarized as follows:

\begin{enumerate}[leftmargin=*,itemsep=2pt,topsep=3pt]
\item \textbf{A dual-system paradigm for contact-rich dexterous manipulation.} We introduce SageVLA-D0, an asynchronous framework in which the task policy (System~1) provides hybrid guidance to the interaction policy (System~0) through cached vision--language context and a time-indexed arm trajectory. System~1 plans coordinated arm and hand actions at 10\,Hz. Between planning updates, System~0 reuses the latest available guidance and incorporates fresh pose and wrist-force measurements to refine arm motion at 40\,Hz while the hand follows the System~1 plan. We also introduce a reusable skill that guides a GPT agent in profiling VLA inference, implementing optimizations such as Triton kernel fusion, and validating their accuracy and latency on GPU. Across four real-world tasks, hybrid guidance achieves 87.50\% mean success, compared with 73.33\% for latent action guidance and 43.33\% for semantic guidance alone.
\item \textbf{A two-stage pretraining paradigm for the dual-system policy.} To build high-quality training data, we curate trajectories using 37 configurable filtering rules that remove invalid observations and redundant motions while preserving critical gripper transitions. We first pretrain System~1 on human and robot manipulation data to generate coordinated arm and hand plans. Next, with System~1 frozen, we pretrain System~0 on paired position-force sequences supervised by future arm poses and wrist wrenches, conditioned on System~1's planned arm trajectory—which consistently guides System~0 across both training and deployment. On the cross-extraction task, this position-force pretraining boosts the success rate from 60\% to 80\% and lowers peak contact force from 37.55 N to 27.93 N compared to initializing from the InternVLA-A1.5 action expert (with force feedback enabled in both settings).
\item \textbf{A systematic evaluation of dexterous planning and contact adaptation.}  The D0-S1 variant uses System~1 alone and achieves the highest overall success rate among the methods compared on both the DexJoCo randomized-object split (66.18\%) and the 19-task DexVerse split (53.79\%). D0-S1 also achieves competitive results on Bench2Dex. Across six real-world contact-rich tasks, the complete SageVLA-D0 system achieves 85.71\% mean success, compared with 45.71\% for D0-S1. Further experiments examine how System~0's inputs, refinement frequency, and training choices affect task success.
\end{enumerate}

%% file: sections/d0r_02_framework.tex
\section{The SageVLA-D0 Framework}
\label{sec:method}
% \subsection{Overview of the Asynchronous Dual-System Policy}
% System~1 uses a vision--language model (VLM) to produce a common plan for the arm and hand. At each local update, System~0 reuses the latest published plan and incorporates the measurements available at that instant. Figure~\ref{fig:d0_dual_policy_detail} shows the information passed between the policies.

% At a VLA observation time $u_k$, the input comprises images $I_k$, an
% instruction $\ell$, measured robot state $s_k$, and static metadata
% $m_{\mathrm{stat}}$. The policy produces an arm trajectory $A_k$, hand
% actions $G_k$, and VLM memory $C_k^{\mathrm{VLM}}$:
% \begin{equation}
%  (A_k,G_k,C_k^{\mathrm{VLM}})=
%  \vlapolicy(I_k,\ell,s_k,m_{\mathrm{stat}}).
%  \label{eq:vla_interface}
% \end{equation}
% At a local decision time $t$, the interaction policy uses the associated
% VLA bundle and physical history $H_t$ to generate arm poses,
% \begin{equation}
%  \hat P_t=\intpolicy(C_k^{\mathrm{VLM}},A_k,H_t,m_t;p_t,R_t),
%  \label{eq:local_interface}
% \end{equation}
% where $m_t$ describes the timing of the cached context and $(p_t,R_t)$ is the measured arm pose at the local decision. System~1 observes $s_k$ at $u_k$. System~0 uses the pose at $t$ to define its local frame and can incorporate new measurements between VLM calls.
\subsection{Overview of the Asynchronous Dual-System Policy}

\begin{figure}[!htbp]
    \centering
    \includegraphics[width=\linewidth]{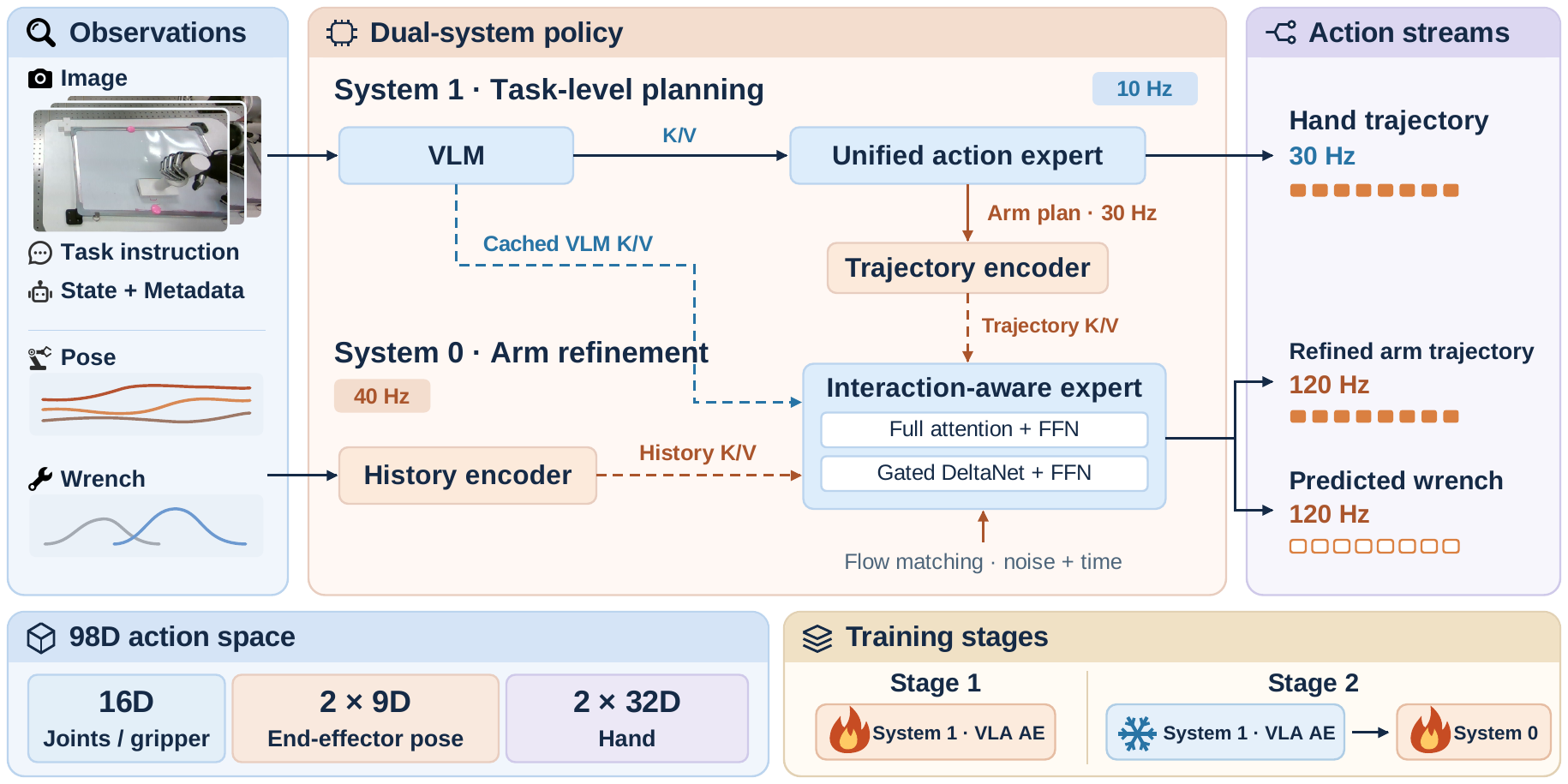}
    \caption{\textbf{Dual-policy architecture.} System~1 plans arm and hand actions. System~0 refines the arm
plan using cached vision--language context and recent pose and wrist-wrench measurements.
Bottom: the 98-dimensional action space and two training stages.}
    \label{fig:d0_dual_policy_detail}
\end{figure}

SageVLA-D0 couples a vision--language--action (VLA) policy for task-level planning (System~1) with an interaction policy for local arm refinement (System~0), as shown in \reportref{Figure}{fig:d0_dual_policy_detail}. At 10\,Hz, System~1 plans coordinated arm and hand actions. It provides two forms of guidance to System~0: cached vision--language context that describes the intended interaction, and a predicted arm trajectory that serves as a motion reference. System~0 runs at 40\,Hz, using this guidance together with recent arm poses and wrist force and torque measurements to refine the arm motion. While System~1 computes its next plan, System~0 continues to update the arm using the latest available plan and fresh measurements. The hand follows the actions planned by System~1.

At observation time $u_k$, System~1 takes camera images $I_k$, the language instruction $\ell$, the measured robot state $s_k$, and static metadata $m_{\mathrm{stat}}$ as inputs. It predicts an arm trajectory $A_k$ and hand actions $G_k$, and makes the context $C_k^{\mathrm{VLM}}$ from its vision--language model available to System~0:
\begin{equation}
    (A_k, G_k, C_k^{\mathrm{VLM}})
    = \vlapolicy(I_k, \ell, s_k, m_{\mathrm{stat}}).
    \label{eq:vla_interface}
\end{equation}

At each refinement step $t$, System~0 uses the arm trajectory and context from the most recently completed System~1 update, denoted by $k$. It combines these with the recent history of arm poses and wrist wrenches $H_t$ to predict a local arm trajectory $\hat{P}_t$:
\begin{equation}
    \hat{P}_t
    = \intpolicy(C_k^{\mathrm{VLM}}, A_k, H_t, m_t; p_t, R_t).
    \label{eq:local_interface}
\end{equation}
The metadata token $m_t$ encodes the age $t-u_k$ of the cached System~1
guidance, the end-effector pose at the observation time $u_k$, and the
sampling period of the pose--wrench history. System~0 uses the current
measured pose $(p_t,R_t)$ as the reference for trajectory conditioning
and prediction, allowing it to reuse System~1 guidance while refining arm
motion from fresh feedback.

\subsection{System 1: Task-Level Arm--Hand Planning}
\label{sec:model_architecture}
\label{sec:dexterous}
\label{sec:representation}

\looseness=-1 System~1 predicts a sequence of 50 coordinated arm and hand actions from camera images, a language instruction, and the observed state. We initialize System~1 from InternVLA-A1.5~\citep{internvla_a15} and continue pretraining it on human and robot manipulation data alongside vision--language examples. Its vision--language backbone encodes the inputs, and its action expert generates continuous arm and hand actions. Following the A1.5 training approach, we combine flow matching on valid action dimensions, token prediction, and latent foresight supervision from a frozen video model. Each example contributes to the objectives supported by its annotations, as detailed in \reportref{Section}{sec:stage1}.

Drawing on the cross-embodiment alignment approach of Qwen-RobotManip~\citep{yuan2026qwenrobotmanip}, we use a shared 98-dimensional layout for states and actions while retaining the coordinate conventions of each data source. The layout allocates 16 dimensions to native joints and grippers, nine to each end-effector pose (3D position and a 6D rotation representation), and 32 to each hand. Within each hand block, we follow UniDex's Function-Actuator-Aligned Space (FAAS)~\citep{zhang2026unidex} and map actuators with similar functions to the same slots across different hands. We normalize valid coordinates using source-specific statistics and exclude unavailable coordinates and padded steps from the action loss.

We extend the InternVLA-A1.5 input format by appending embodiment and action metadata to the task instruction for each manipulation example. This metadata identifies the embodiment and available camera views, specifies which action blocks System~1 should predict, and describes the coordinate conventions for end-effector poses and hand joints. For example, a wrist trajectory from egocentric human data can be expressed in the camera frame at the start of the action sequence, while a robot trajectory can be expressed in the robot base frame. Both use the same pose slots in the 98-dimensional layout, and the metadata tells System~1 which reference frame applies.

\subsection{Hybrid Guidance: Semantic Context and Arm Trajectories}
\label{sec:context}
System~0 reuses the cached keys and values from System~1's vision--language backbone as semantic guidance. For motion guidance, System~0 uses the arm trajectory decoded by System~1, which contains 50 poses sampled at 30\,Hz. At each refinement step, we express the planned poses relative to the current end-effector pose, with translations and rotations expressed in the robot base frame. A trajectory encoder embeds each pose together with its sample time and projects the resulting features into layer-specific keys and values, denoted by $(K_A^{(l)}, V_A^{(l)})$ for layer $l$.

At each refinement step, System~0 also reads up to 50 recent pairs of measured arm poses and wrist wrenches. Separate pose and wrench MLPs, time features, and layerwise
projections form history memory $(K_H^{(l)},V_H^{(l)})$. Wrench denotes
six signed force/torque components. A shared validity mask excludes
unavailable history samples. The pretraining configuration
uses paired pose--wrench history or masks the history entirely; it does
not independently remove pose while retaining the corresponding wrench.
This history is distinct from the state supplied to the VLM.

The full-attention context is
\begin{equation}
\begin{aligned}
 K_C^{(l)}&=[K_{\mathrm{VLM}}^{(l)};K_A^{(l)};K_H^{(l)}],\\
 V_C^{(l)}&=[V_{\mathrm{VLM}}^{(l)};V_A^{(l)};V_H^{(l)}].
\end{aligned}
 \label{eq:direct_context}
\end{equation}
\looseness=-1 Concatenation is along the token dimension. VLM memory retains the
source layer identity, validity mask, and post-rotary keys. Full-attention
layers expose this prefix to the generated suffix. The suffix contains
one metadata token and the noisy future trajectory, with bidirectional
attention within the suffix. Gated DeltaNet layers process the suffix
causally and do not receive the context prefix.

\subsection{System 0: Contact-Aware Arm Refinement}
\label{sec:sys0}

System~0 jointly models future end-effector poses and 6D wrist wrenches through
conditional flow matching. Both predictions are conditioned on System~1's
guidance and the latest pose and wrist-wrench history, and supervised
with future measurements from the same recording. At each refinement
step, System~0 uses two Euler integration steps to generate a 50-step local
arm trajectory from Gaussian noise. The predicted poses are relative
to the end-effector pose measured at the start of the update, with
translations and rotations expressed along the robot base axes. 

For execution, we convert these relative poses to absolute targets for
the arm position controller. System~0 updates the arm trajectory as new
measurements arrive, while the hand continues to follow System~1's plan.
\FloatBarrier

%% file: sections/d0r_05_deployment.tex
\section{Inference and Real-Robot Deployment}
\label{sec:inference}
\subsection{Agentic VLA Inference Acceleration}
\label{sec:acceleration_infra}\label{sec:triton}\label{sec:acceleration_results}
We use an agentic optimization workflow to accelerate VLA inference (\reportref[a]{Figure}{fig:d0_toolkit}). The agent profiles native execution, selects optimization recipes for the measured bottlenecks, and validates each change by comparing action outputs and measuring latency on the target GPU. Validated recipes can be reused across models.

\begin{figure}[!t]
\centering
\includegraphics[width=.82\linewidth]{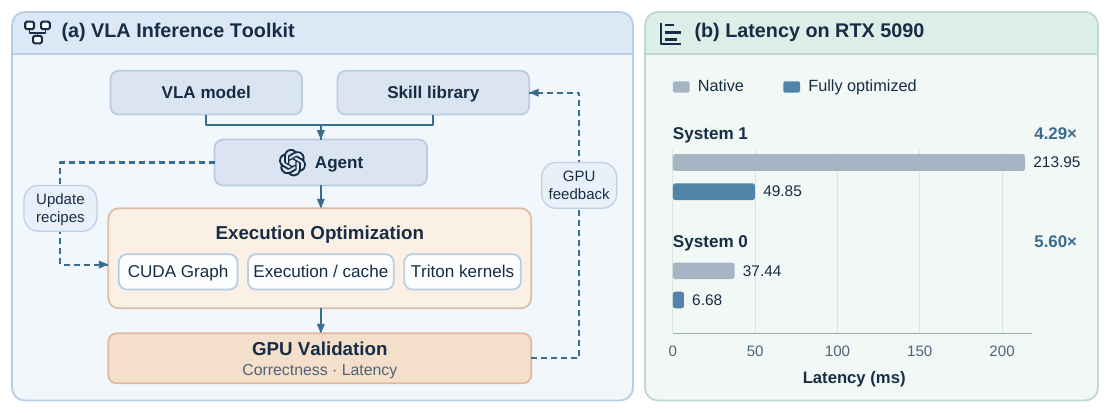}
\par\vspace{3pt}
\includegraphics[width=.82\linewidth]{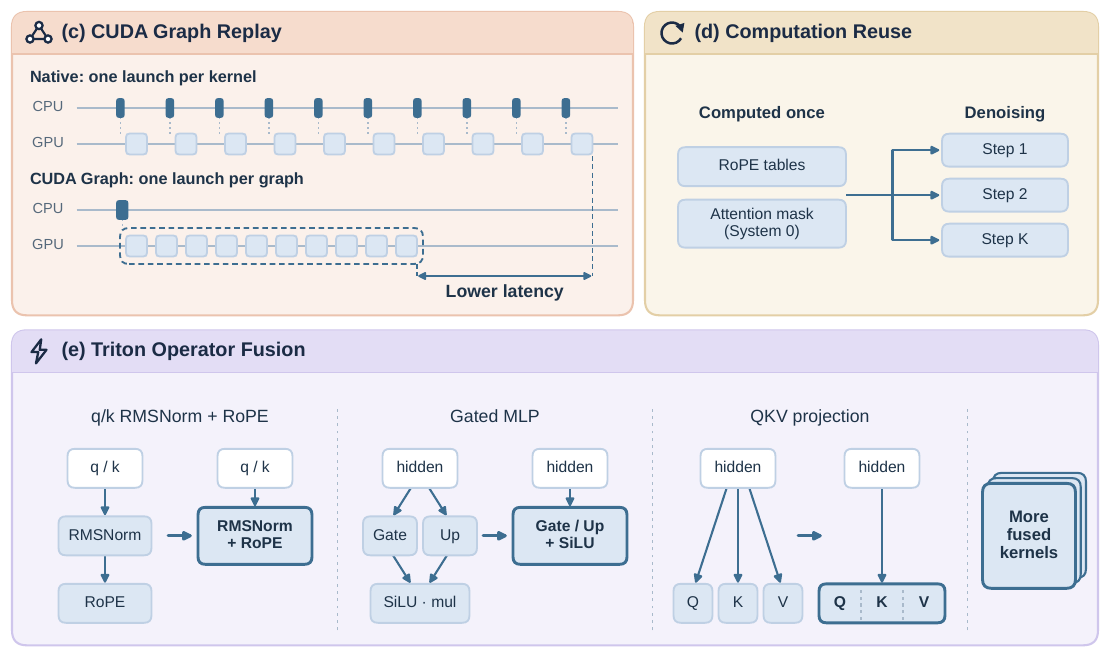}
\caption{\textbf{Agentic VLA inference acceleration.} (a) Agent workflow for optimization and GPU
validation. (b) Independently measured per-module latency on an RTX~5090, before and after
optimization. (c--e) CUDA Graph replay, reuse across denoising steps, and Triton operator
fusion.}
\label{fig:d0_toolkit}
\end{figure}

CUDA Graph replay reduces kernel launch overhead (\reportref[c]{Figure}{fig:d0_toolkit}). System~1 uses separate graphs for the vision encoder and for the VLM prefix with its 10-step denoising loop. System~0 captures trajectory alignment, history encoding, and two denoising steps in one graph. System~1 publishes VLM keys and values to a dedicated buffer so later replays cannot overwrite the context used by System~0.

Both systems reuse rotary position embeddings across denoising steps, and System~0 also reuses its attention mask (\reportref[d]{Figure}{fig:d0_toolkit}). Triton kernels fuse query/key RMS normalization with rotary embeddings and combine gate and up projections with SiLU gating. System~0 also uses fused QKV projections (\reportref[e]{Figure}{fig:d0_toolkit}). These kernels build on Realtime-VLA and FluxVLA~\citep{ma2025runningvlasrealtimespeed,li2026fluxvlaengineonestopvla}.

In independent benchmarks on an RTX~5090, these optimizations reduced System~1 latency from 213.95 to 49.85\,ms ($4.29\times$) and System~0 latency from 37.44 to 6.68\,ms ($5.60\times$) (\reportref[b]{Figure}{fig:d0_toolkit}). Under matched inference settings, native and optimized execution produced bit-for-bit identical actions on 100 recorded observations from six tasks, both for standalone System~1 and for the full system.

\subsection{Asynchronous Inference on the Robot}
\label{sec:timing}
\paragraph{Concurrent execution.}
During deployment, the two experts run on separate CUDA streams and
share the streaming multiprocessors of a single NVIDIA RTX~5090. With
System~1 running at 10\,Hz, System~0 sustained 40\,Hz and 60\,Hz in the
corresponding concurrent runs. The 10/40\,Hz schedule below is the
default for real-world evaluation.

\reportref{Figure}{fig:ref_schedule} illustrates
the asynchronous execution schedule. At the start of each 100\,ms task
cycle \(k\), System~1 processes the latest visual observations, task
instruction, and proprioceptive state, and stages a bundle
\(B_k=(C_k,A_k,u_k)\) containing the cached VLM context, the predicted
arm trajectory, and the observation timestamp. \(B_k\) is published at
the end of cycle \(k\), so the latest valid bundle during cycle \(k\) is
\(B_{k-1}\) and arm guidance lags the visual observation by one task
cycle. System~0 updates every 25\,ms (40\,Hz), combining \(B_{k-1}\) with the
latest pose--force history. Reusing the cached K/V pairs avoids another
VLM forward pass. A metadata token encodes the elapsed time from the
visual observation to the refinement decision. During training, we
simulate this delay by pairing visual observations with later refinement
decisions and using the same encoding.

\begin{figure}[!htb]
\centering
\includegraphics[width=\linewidth]{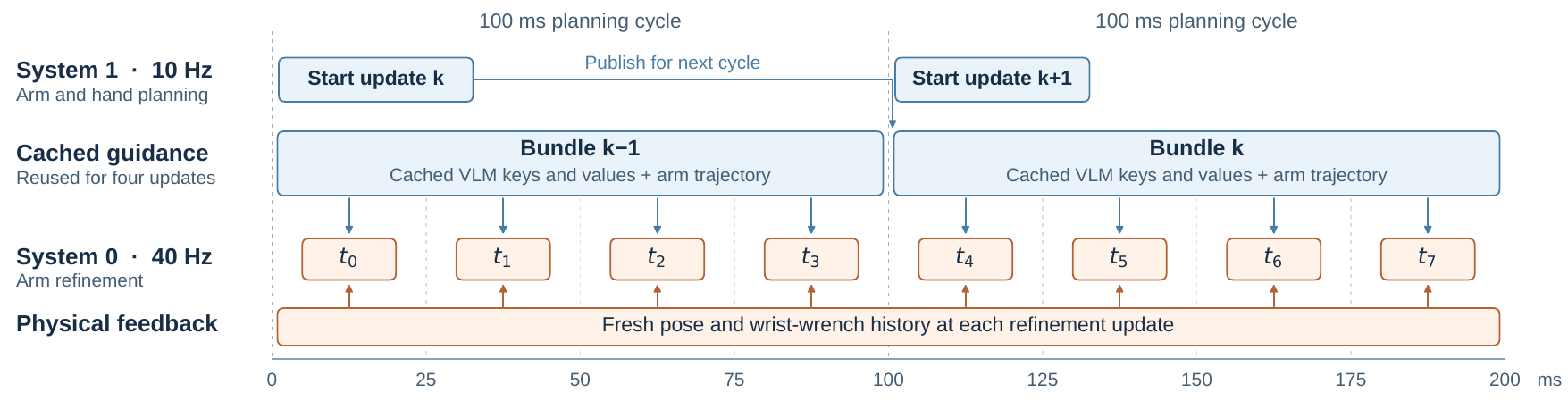}
\caption{\textbf{System~1 planning and System~0 refinement over two cycles.}
While System~1 computes bundle $k$, System~0 uses bundle $k-1$ for four arm refinements, reading fresh pose and wrist-wrench history every 25\,ms. At the next 100\,ms cycle boundary, System~0 switches to bundle $k$.}
\label{fig:ref_schedule}
\end{figure}

\paragraph{Chunk replacement.}
Before generating a new arm chunk, System~0 transforms the intended
trajectory relative to the current arm pose and decision timestamp.
A controller replaces its active chunk when it receives a prediction
from a newer observation with valid remaining targets. At each control
step, it executes the first target whose timestamp meets or exceeds
the current time.

\paragraph{Arm and hand control rates.}
Arm commands track System~0's force-conditioned output at a 120\,Hz
controller rate. Because hand tactile sensing is absent from our policy
inputs, hand commands follow vision-conditioned System~1
predictions. System~1 predicts each 50-step hand chunk directly on a 30\,Hz
grid.

%% file: sections/d0r_04_training.tex
\section{Training Recipe}
\label{sec:training}

\reportref{Section}{sec:data} describes the data sources and sampling mixtures used in the two pretraining stages.

\subsection{Stage 1: Dexterous Task-Policy Pretraining}
\label{sec:stage1}
We initialize System~1 from InternVLA-A1.5~\citep{internvla_a15} and continue pretraining on the manipulation trajectories and vision--language data in \reportref{Section}{sec:data}. For each manipulation example with valid action annotations, System~1 predicts a 50-step action sequence in the shared 98-dimensional layout. We normalize actions according to their source and mask missing dimensions and padded targets. At this stage, force-sensing datasets provide motion and action supervision only.

The training objective combines flow matching on valid action targets, token prediction, and latent foresight supervision from a frozen video teacher:

\begin{equation}
\mathcal L_{\mathrm{VLA}}
=10\mathcal L_{\mathrm{act}}
+\mathcal L_{\mathrm{tok}}
+\mathcal L_{\mathrm{fore}}.
\label{eq:stage1_objective}
\end{equation}
We apply each loss only to examples with the corresponding supervision. The token loss covers vision--language targets and, for eligible manipulation examples, FAST action tokens.

\subsection{Stage 2: Position-Force Pretraining with System 1 Guidance}
\label{sec:stage2}
We freeze the pretrained System~1 and use its action expert to initialize the System~0 backbone. At each training decision, System~1 supplies two inputs: cached vision--language context and its predicted arm trajectory. System~0 encodes this trajectory through the same interface used at deployment. From the position-force recording, it also receives the arm poses and wrist wrenches observed up to the decision time.

The subsequent poses and wrenches from the same recording provide the training targets. We train System~0 by conditional flow matching, with an auxiliary loss for wrist-wrench prediction:

\begin{equation}
    \mathcal{L}_{\text{System~0}}
    = \mathcal{L}_{\mathrm{pose}}
    + \lambda_{\mathrm{w}} \mathcal{L}_{\mathrm{wrench}} .
    \label{eq:sys0_loss}
\end{equation}
Both losses measure mean squared error in flow velocity. We compute $\mathcal{L}_{\mathrm{pose}}$ over nine pose channels and $\mathcal{L}_{\mathrm{wrench}}$ over six force and torque channels, with $\lambda_{\mathrm{w}}=0.3$. \reportref{Appendix}{app:implementation} gives the batch sizes, update budgets, and learning-rate schedules for pretraining, along with the task-specific fine-tuning settings.

\subsection{Task-Specific Post-Training}
\label{sec:training_details}
For each real-world task, we first fine-tune System~1 on task demonstrations. We then freeze the adapted policy and use its guidance to fine-tune System~0. For simulation benchmarks, we adapt System~1 to each benchmark's observation and action spaces.

%% file: sections/d0r_03_data.tex
\section{Pretraining Data}
\label{sec:data}
\begingroup
\setlength{\intextsep}{3pt}
\begin{figure}[!htbp]
\centering
\includegraphics[width=\linewidth]{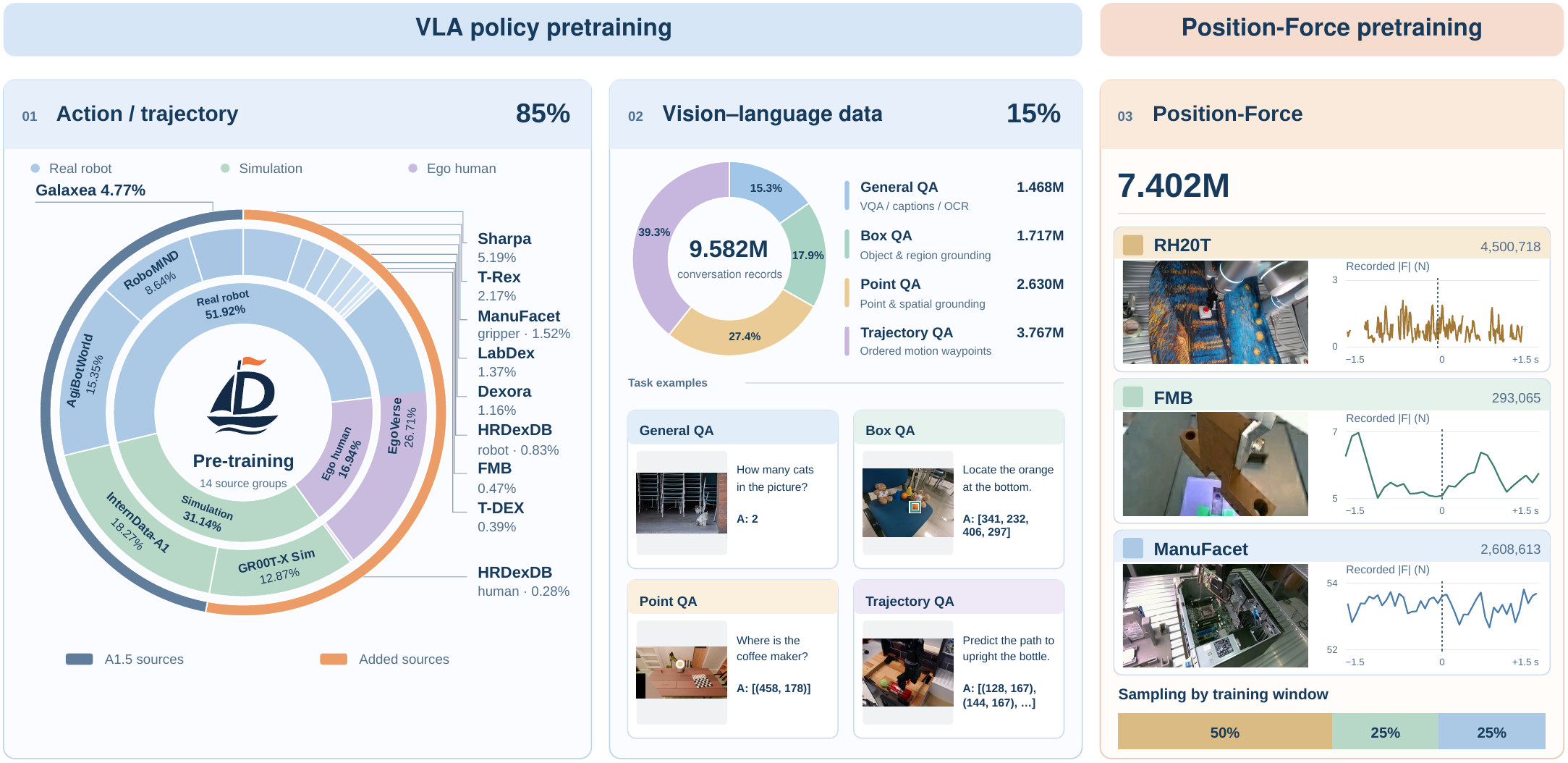}
\setlength{\abovecaptionskip}{4pt}
\def\normalsize{\fontsize{8.5}{10}\selectfont}
\caption{\textbf{Pretraining streams.} Left: expected sampling shares for manipulation trajectories,
grouped by source family. Middle: vision--language records by answer format. Right: eligible
position-force windows from RH20T, FMB, and ManuFacet, sampled at 50\%, 25\%, and 25\%,
respectively.}
\label{fig:d0_data_mixture}
\end{figure}
\endgroup

\looseness=-1 We use two data mixtures to pretrain SageVLA-D0 (\reportref{Figure}{fig:d0_data_mixture}). For System~1, we combine robot demonstrations and human manipulation trajectories with vision--language data. The manipulation corpus spans 19 datasets and approximately 1.19 billion frames (12,016 hours at the original recording rates). For System~0, we use synchronized end-effector poses and wrist-wrench measurements from RH20T, ManuFacet, and FMB. Force-sensing records contribute motion supervision in both stages. In the second stage, their wrench measurements also provide the feedback that System~0 uses to refine arm motion.

\subsection{Manipulation and Vision--Language Data}
\label{sec:data_mixtures}
Following InternVLA-A1.5~\citep{internvla_a15}, we pretrain System~1 jointly on manipulation trajectories and vision--language data.
In Stage~1, we sample from the manipulation trajectory stream and the vision--language stream with probabilities 85\% and 15\%, respectively.

\paragraph{Manipulation trajectories.}
Robot demonstrations and human manipulation recordings provide observations for predicting future visual representations and, when available, continuous action targets.
General robot sources include InternData-A1~\citep{tian2025interndataa1}, GR00T-X-Embodiment-Sim~\citep{nvidia2025grootxembodimentsim}, AgiBotWorld~\citep{agibotworld2025colosseo}, RoboMIND~\citep{hou2025robomind2}, and Galaxea~\citep{jiang2025galaxea}.
We also use robot demonstrations from the ABC, EVA, and YAM subsets of EgoVerse~\citep{punamiya2026egoverse}.
Dexterous manipulation sources include Sharpa~\citep{sharpadex_v1_2026}, Dexora~\citep{zhang2026dexora}, T-DEX~\citep{guzey2023dexterity}, LabDex~\citep{tang2026labdex}, T-Rex~\citep{niu2026trextactilereactivedexterousmanipulation}, and the robot portion of HRDexDB~\citep{lim2026hrdexdb}.
Human recordings come from the human subsets of EgoVerse (Aria, Mecka, and Scale)~\citep{punamiya2026egoverse} and the human portion of HRDexDB.
For recordings with force measurements, Stage~1 uses only the motion and action annotations and omits force supervision.

Within the manipulation trajectory stream, we sample a dataset family with probability proportional to the square root of its valid window count, and then draw a window uniformly from that family.
\reportref{Figure}{fig:d0_cleaning} outlines how we curate trajectories before sampling these windows.

To retarget hand motion for examples from Aria, Mecka, Scale, and the human portion of HRDexDB, we sample uniformly from five target hand profiles (Wave, Revo 2, WUJI 1, Allegro, and WUJI 2).
We map each hand's retargeted joint values to the corresponding 32-dimensional block in the shared 98-dimensional layout (\reportref{Section}{sec:representation}) and use a mask to mark valid dimensions.
If a human sample fails the retargeting quality check, we discard all action targets for the entire sample and retain its video only for predicting future visual representations.

\paragraph{Vision--language co-training.}
The vision--language stream contains 9.58 million conversation records covering general visual question answering, box and point grounding, and trajectory-related instructions.
Sources include selected subsets of LLaVA-OneVision~\citep{li2024llava}, InternData-M1~\citep{contributors2025internroboticsrepo}, RefSpatial~\citep{zhou2025roborefer}, RoboPoint~\citep{yuan2024robopoint}, PixMo-Points~\citep{deitke2024molmo}, and MolmoAct~\citep{lee2025molmoact}.

\subsection{Position-Force Data}
\looseness=-1 To train System~0, we pair a recent history of end-effector poses and wrist wrenches with the subsequent arm trajectory from the same recording. We draw 50\% of training windows from RH20T~\citep{fang2024rh20t}, 25\% from FMB~\citep{luo2025fmb}, and 25\% from ManuFacet~\citep{deng2026facet0} (\reportref{Figure}{fig:d0_data_mixture}, right). RH20T records six-axis wrist force and torque at 100\,Hz alongside end-effector poses sampled at the same rate, providing high-frequency contact measurements between successive camera frames. The FMB and ManuFacet recordings used here have nominal sampling rates of 10 and 15\,Hz, respectively. We resample valid position-force sequences onto an 80--120\,Hz grid to construct training targets, using linear interpolation for position and wrench and spherical linear interpolation (SLERP) for orientation.

\subsection{Data Curation}
\label{sec:data_cleaning}
We designed 37 configurable filtering rules covering four categories: structure, motion, signal quality, and visual validity. \reportref{Figure}{fig:d0_cleaning} illustrates the four categories, and \reportref{Table}{tab:robomind2_curation} in \reportref{Appendix}{app:robomind2_curation} groups the checks by type and gives example triggers and default actions.

\begingroup
\setlength{\intextsep}{3pt}
\begin{figure}[!htbp]
\centering
\includegraphics[width=.90\linewidth]{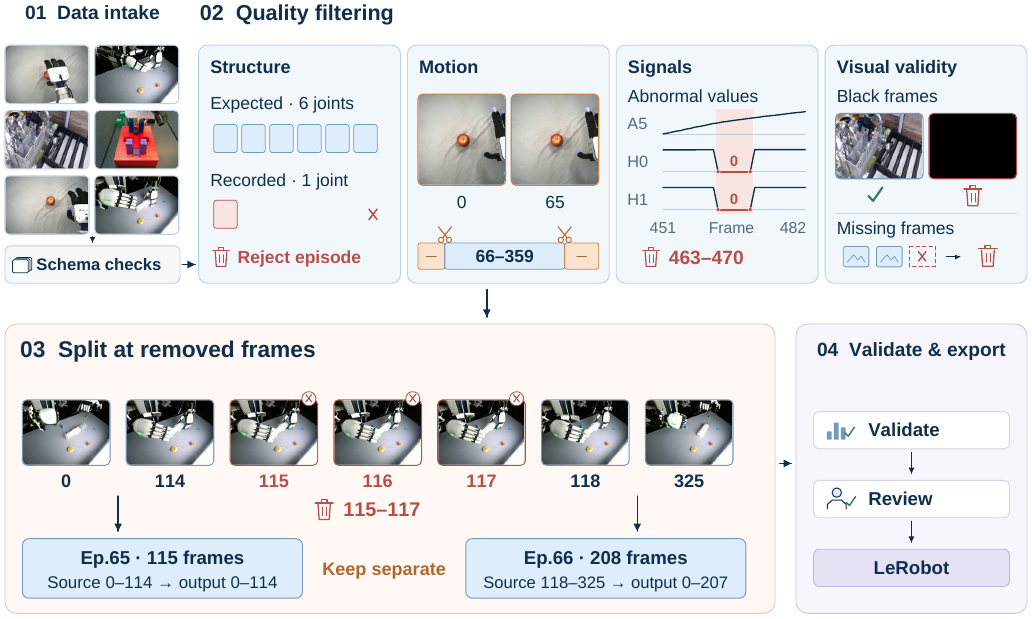}
\setlength{\abovecaptionskip}{4pt}
\def\normalsize{\fontsize{8.5}{10}\selectfont}
\caption{\textbf{Data curation.} Schema and quality checks precede redundancy filtering. Invalid
intervals split trajectories so training windows never span a gap.}
  \label{fig:d0_cleaning}
\end{figure}
\endgroup

\noindent\textbf{(1) Structural checks.} We verify required fields, dimensions, and timestamps against the source schema. For example, we discard an episode in which the hand action has one recorded dimension although the schema specifies six.

\noindent\textbf{(2) Motion checks.} We trim redundant frames at the start and end of trajectories. Where gripper or contact signals are available, we use them to preserve meaningful transitions and stationary intervals, such as when the robot holds an object.

\noindent\textbf{(3) Signal checks.} We screen recorded signals for nonfinite or otherwise abnormal values. In the example in \reportref{Figure}{fig:d0_cleaning}, all six hand-state channels drop to zero for eight consecutive frames while the arm continues to move.

\noindent\textbf{(4) Visual checks.} We check camera streams for missing frames and unusable views. When one camera produces only black images, we exclude that view and retain the valid cameras.

When we remove frames from the middle of an episode, we split the trajectory at the gap. We draw each training window from a single continuous segment. Before export, we check segment boundaries and minimum lengths, recompute metadata, and retain a mapping from each output frame to its source frame for visual review.

%% file: sections/d0r_06_experiments.tex
\section{Experiments}
\label{sec:experiments}

\subsection{Evaluation Scope}

We evaluate SageVLA-D0 on real-world contact-rich manipulation tasks. We ablate System~0's force input, refinement frequency, guidance representation, position-force pretraining, future wrist-wrench prediction, and metadata token. On dexterous simulation benchmarks, we evaluate System~1 as a standalone policy after benchmark-specific adaptation.

\subsection{Real-World Evaluation}
\label{sec:realworld}

\subsubsection{Experimental Setup}
\label{sec:experimental_setup}
\label{app:provenance}

We use a 7-DoF Flexiv Rizon 4s arm with a BrainCo Revo 2 (6 DoF) or a WUJI 1 (20 DoF) dexterous hand. Pipetting uses the WUJI 1, and the other five tasks use the Revo 2 (\reportref{Figure}{fig:ref_hardware}). Six tasks cover object reorientation, constrained insertion, and tool use: cross extraction, box flipping, whiteboard wiping, deep-hole insertion, test-tube insertion, and pipetting. Whiteboard wiping includes in-domain (ID) and out-of-domain (OOD) evaluation with board-height variations, giving seven evaluation settings in total.

We compare SageVLA-D0 with $\pi_{0.5}$~\citep{black2025pi05}, ImplicitRDP~\citep{chen2026implicitrdp}, ForceVLA~\citep{yu2025forcevla}, and InternVLA-A1.5~\citep{internvla_a15}. We also evaluate System~1 alone and the coupled system with force input masked. Each method is evaluated over 15 trials per setting. Success rate is the fraction of trials meeting the task-specific completion criteria. Mean success is the unweighted average across all seven settings. \reportref{Table}{tab:realworld_main} reports success rate, peak force where available, force-input access, and inference frequency.

\begin{figure}[!htbp]
\centering
\includegraphics[width=.50\linewidth]{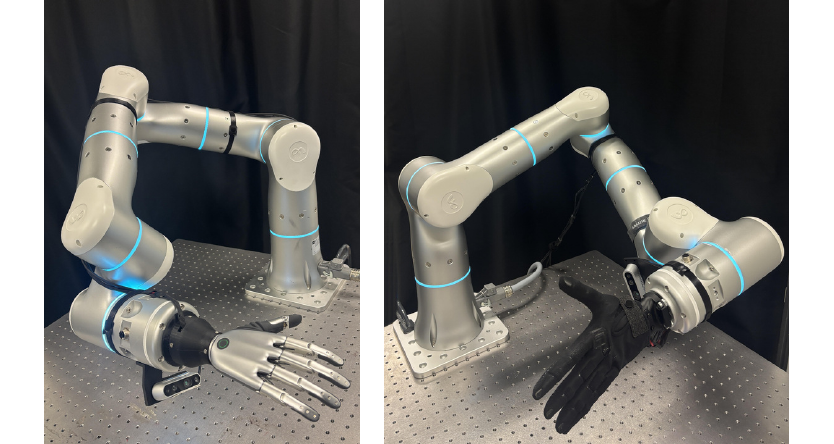}
\caption{\textbf{Robot hardware.} Flexiv Rizon 4s with a BrainCo Revo 2 (left) or WUJI 1 (right).}
\label{fig:ref_hardware}
\end{figure}

We collect 150 demonstrations per real-world task. Cross extraction uses three slider--stem configurations, deep-hole insertion uses three rod lengths, box flipping uses three box-to-barrier distances, and whiteboard wiping uses three board heights. We collect 50 demonstrations per configuration for each of these four tasks. This variation discourages overfitting to fixed trajectories, helping assess the contributions of force feedback and high-frequency refinement. Test-tube insertion and pipetting emphasize longer-horizon execution and more extensive dexterous manipulation. All methods are post-trained on the same task-specific demonstration sets, and the baselines follow their respective official post-training recipes. All real-world policies run on an NVIDIA RTX 5090. We use 10\,Hz for System~1 and 40\,Hz for System~0 by default. \reportref{Section}{sec:inference} describes the deployment and inference optimizations.

\reportref{Figure}{fig:ref_tasks} in \reportref{Appendix}{app:realworld_protocol} shows the task sequences and fixtures. \reportref{Table}{tab:ref_protocol} and \reportref{Table}{tab:ref_criteria} give the shared evaluation protocol and task-specific completion criteria.

\subsubsection{Main Results}

\begin{table}[!htbp]
\centering
\caption{\textbf{Real-world manipulation performance.}
SR: success rate (\%); PF: peak force (N).
Mean is the unweighted average SR across seven settings.
ID/OOD denote in-domain/out-of-domain wiping heights.
Force indicates whether force feedback is used ($\checkmark$/$\times$).
FPS is policy inference rate (Hz); paired SageVLA-D0 rates are System~1/System~0.
Bold and underline mark the two highest distinct SR values in each column.}
\label{tab:realworld_main}

\begingroup
\small
\setlength{\tabcolsep}{3pt}
\renewcommand{\arraystretch}{1.15}

\begin{adjustbox}{max width=\linewidth}
\begin{tabular}{@{}lcc*{13}{c}@{}}
\toprule

Method
& Force
& FPS
& \multicolumn{2}{c}{\makecell{Cross\\extraction}}
& \multicolumn{2}{c}{\makecell{Box\\flipping}}
& \multicolumn{2}{c}{\makecell{Whiteboard\\wiping (ID)}}
& \multicolumn{2}{c}{\makecell{Whiteboard\\wiping (OOD)}}
& \multicolumn{2}{c}{\makecell{Deep-hole\\insertion}}
& \makecell{Test-tube\\insertion}
& Pipetting
& Mean \\

\cmidrule(lr){4-5}
\cmidrule(lr){6-7}
\cmidrule(lr){8-9}
\cmidrule(lr){10-11}
\cmidrule(lr){12-13}
\cmidrule(lr){14-14}
\cmidrule(lr){15-15}
\cmidrule(lr){16-16}

& &
& SR$\uparrow$ & PF
& SR$\uparrow$ & PF
& SR$\uparrow$ & PF
& SR$\uparrow$ & PF
& SR$\uparrow$ & PF
& SR$\uparrow$
& SR$\uparrow$
& SR$\uparrow$ \\

\midrule

$\pi_{0.5}$
& $\times$
& 15
& 6.67 & 43.65
& 6.67 & 6.96
& \textbf{100.00} & 20.26
& \underline{66.67} & 31.36
& \underline{53.33} & 26.28
& \underline{80.00}
& 60.00
& \underline{53.33} \\

InternVLA-A1.5
& $\times$
& 5
& 13.33 & 17.97
& 33.33 & 13.37
& 53.33 & 11.09
& 33.33 & 24.83
& 20.00 & 10.62
& \underline{80.00}
& 53.33
& 40.95 \\

ForceVLA
& $\checkmark$
& 10
& 13.33 & 39.55
& 40.00 & 40.38
& 46.67 & 10.96
& 46.67 & 33.96
& 13.33 & 40.95
& 46.67
& 26.67
& 33.33 \\

\rowcolor{black!6}
\textbf{System~1}
& $\times$
& 10
& 13.33 & 15.68
& 33.33 & 9.98
& \underline{66.67} & 14.03
& 33.33 & 28.48
& 26.67 & 8.23
& \underline{80.00}
& \underline{66.67}
& 45.71 \\

\midrule

ImplicitRDP
& $\checkmark$
& 1/10
& \underline{20.00} & 35.24
& \underline{73.33} & 33.57
& 33.33 & 18.59
& 20.00 & 30.87
& 26.67 & 42.43
& 26.67
& 0.00
& 28.57 \\

\rowcolor{black!6}
\textbf{D0 w/o Force}
& $\times$
& 10/40
& 6.67 & 6.39
& 26.67 & 7.04
& \underline{66.67} & 13.69
& 53.33 & 17.77
& 20.00 & 17.05
& 73.33
& 60.00
& 43.81 \\

\rowcolor{black!6}
\textbf{D0}
& $\checkmark$
& 10/40
& \textbf{93.33} & 14.52
& \textbf{80.00} & 17.91
& \textbf{100.00} & 16.34
& \textbf{80.00} & 12.62
& \textbf{80.00} & 12.43
& \textbf{86.67}
& \textbf{80.00}
& \textbf{85.71} \\

\bottomrule
\end{tabular}
\end{adjustbox}

\endgroup
\end{table}

\textbf{SageVLA-D0 achieves the best or tied-best success rate across all seven evaluation settings.} As shown in \reportref{Table}{tab:realworld_main}, it ranks first in six settings and ties $\pi_{0.5}$ on whiteboard wiping at familiar heights. Its mean success of 85.71\% exceeds $\pi_{0.5}$, the runner-up, by 32.38 percentage points. Despite matching ID performance, SageVLA-D0 leads $\pi_{0.5}$ by 13.33 percentage points under OOD whiteboard-height variations, indicating stronger generalization across the evaluated heights.

\textbf{SageVLA-D0 balances compliant motion with the contact force needed for task completion.} On cross extraction and deep-hole insertion, it combines high success with moderate peak forces (\reportref{Table}{tab:realworld_main}), consistent with completing constrained motions while avoiding excessive loading and jamming. Weak contact during insertion can also indicate that the rod has not reached the bottom, so contact provides information about task progress. Box flipping requires sufficient force to maintain contact and raise the box, while whiteboard wiping requires enough friction for thorough erasure. Excessive loading can stall either task. \reportref{Figure}{fig:realworld_success_failure} shows successful executions alongside tilted or misaligned cross extraction (middle row), and contact loss or jamming during box flipping (top row) and whiteboard wiping (bottom row).

\begingroup
\setlength{\intextsep}{4pt}
\begin{figure}[!htbp]
\centering
\includegraphics[width=.78\linewidth]{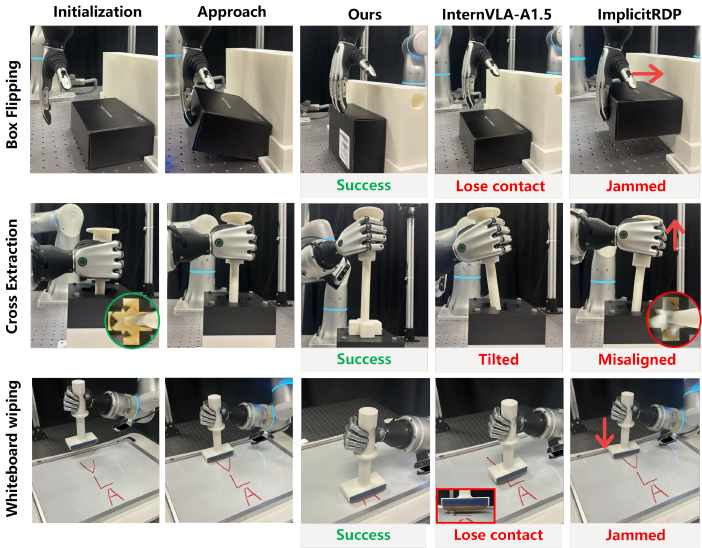}
\setlength{\abovecaptionskip}{3pt}
\def\normalsize{\fontsize{9}{10.5}\selectfont}
\caption{\textbf{Representative real-world successes and failures.} From top to bottom: box flipping,
cross extraction, and whiteboard wiping.}
\label{fig:realworld_success_failure}
\end{figure}
\endgroup

\textbf{Force feedback enables effective high-frequency refinement.} Adding force-conditioned System~0 at 40\,Hz improves mean success from 45.71\% for standalone System~1 to 85.71\% for the full system. Masking force input at the same 10/40\,Hz update rates reduces mean success to 43.81\%, slightly below standalone System~1 (\reportref{Table}{tab:realworld_main}). Without physical feedback, faster updates lack the contact information needed for effective local corrections. The gains therefore depend on coupling rapid refinement with physical feedback.

\subsubsection{Ablation Studies}
\label{sec:ablations}

\paragraph{Refinement Frequency.}\label{sec:frequency} \reportref{Figure}{fig:inference_frequency} evaluates System~0 at 10, 20, 40, and 60\,Hz with force input enabled. We hold the System~1 checkpoint, training data and budget, physical prediction horizon, and evaluation protocol fixed, and keep System~1 at 10\,Hz. The four evaluated task scores are cross extraction, box flipping, whiteboard wiping (including ID and OOD), and test-tube insertion. Mean success is the unweighted average over these four scores.

\begingroup
\setlength{\intextsep}{6pt}
\begin{figure}[!htbp]
\centering
\includegraphics[width=.44\linewidth]{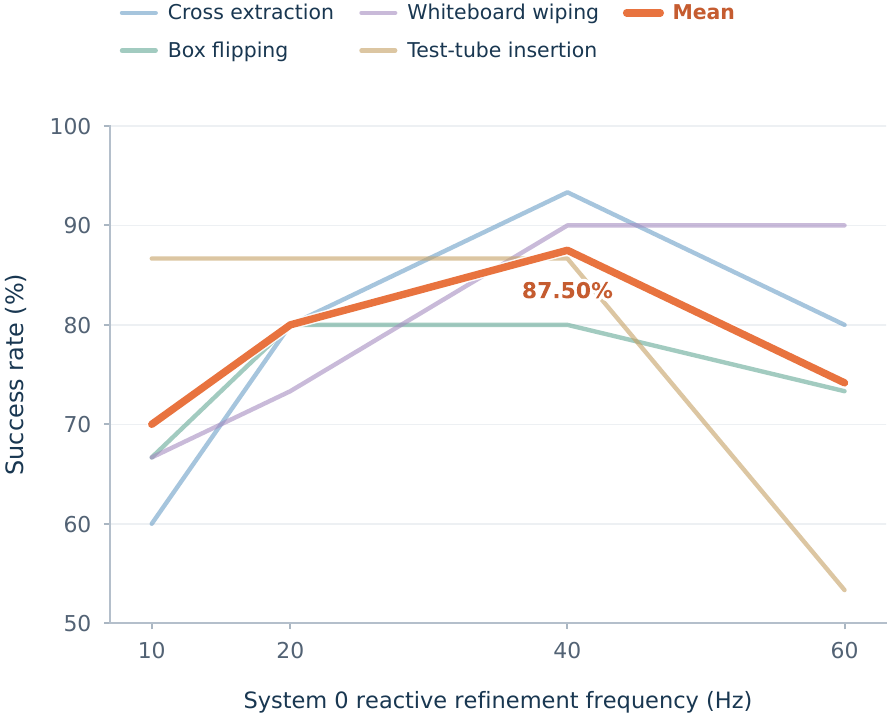}
\setlength{\abovecaptionskip}{4pt}
\def\normalsize{\fontsize{9}{10.5}\selectfont}
\caption{\textbf{Success versus System~0 refinement frequency.} System~1 runs at 10\,Hz with force
feedback enabled for System~0. Whiteboard wiping combines ID and OOD settings.}
\label{fig:inference_frequency}
\end{figure}
\endgroup

\textbf{Increasing reactive refinement frequency from 10 to 40\,Hz improves overall task performance.} These results support the benefit of frequent feedback-driven motion corrections for tasks requiring adjustments to extraction direction or sustained contact during flipping and wiping.

\textbf{The benefit of higher reactive refinement frequency varies across tasks.} Test-tube insertion maintains the same success rate from 10 to 40\,Hz, indicating that a lower reactive refinement frequency is sufficient for strong performance on this task. At 60\,Hz, success declines on three of the four tasks, most markedly in test-tube insertion. We select \textbf{40\,Hz for System~0}, as it achieves the highest mean success among the evaluated frequencies.

\paragraph{Guidance Representation.}\label{sec:interface_ablation} We keep the task-adapted System~1 fixed and compare three guidance interfaces (\reportref{Figure}{fig:sys0_architecture_ablation}). Semantic guidance provides VLM K/V alone as task-level guidance. Latent action guidance additionally supplies the action expert's K/V. Hybrid guidance combines VLM K/V with an encoded explicit trajectory of arm poses and timestamps from System~1. All variants use Gaussian flow initialization and predict complete future poses. Other experimental settings follow the refinement-frequency study.

\begin{figure}[!htbp]
\centering
\includegraphics[width=.77\linewidth]{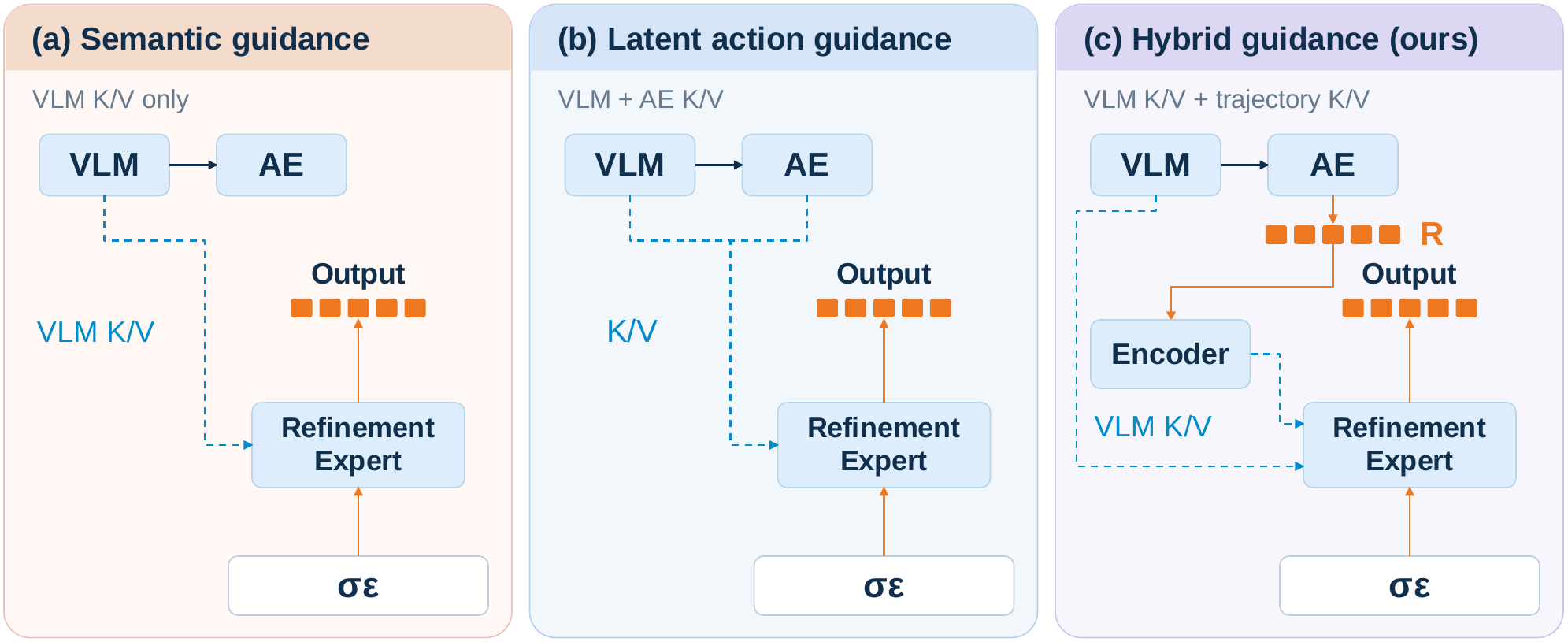}
\caption{\textbf{System~0 guidance interfaces.} Task guidance uses (a) VLM K/V alone, (b) VLM and
action-expert K/V, or (c) VLM and encoded arm-trajectory K/V. All variants use pose--wrench
history and predict full future poses from Gaussian noise.}
\label{fig:sys0_architecture_ablation}
\end{figure}
\begin{table}[!htbp]
\centering
\caption{\textbf{Guidance ablations.}
Success rates (\%) for (a) semantic, (b) latent action, and (c) hybrid guidance
(\reportref{Figure}{fig:sys0_architecture_ablation}).
Whiteboard wiping combines ID and OOD settings.}
\label{tab:variant_ablation}
\begingroup\small\setlength{\tabcolsep}{2pt}\renewcommand{\arraystretch}{1.18}
\begin{adjustbox}{max width=\linewidth}
\begin{tabular}{@{}l*{5}{c}@{}}
\toprule
Variant & \multicolumn{1}{c}{\makecell{Cross\\extraction}} &
\multicolumn{1}{c}{\makecell{Box\\flipping}} &
\multicolumn{1}{c}{\makecell{Whiteboard\\Wiping}} &
\multicolumn{1}{c}{\makecell{Test-tube\\insertion}} & Mean \\
\midrule
(a) & 26.67 & 40.00 & 73.33 & 33.33 & 43.33 \\
(b) & 80.00 & \textbf{93.33} & 80.00 & 40.00 & 73.33 \\
(c) & \textbf{93.33} & 80.00 & \textbf{90.00} & \textbf{86.67} & \textbf{87.50} \\
\bottomrule
\end{tabular}
\end{adjustbox}\endgroup
\end{table}

\textbf{Hybrid guidance achieves the highest four-task mean success}, reaching 87.50\% compared with 73.33\% for latent action guidance and 43.33\% for semantic guidance (\reportref{Table}{tab:variant_ablation}). The pattern is consistent with how much motion planning each interface leaves to System~0. With VLM K/V alone, System~0 must generate a complete local trajectory without a motion reference. Latent action guidance supplies motion-related information through the action expert's K/V, but System~0 must still recover the intended geometry and timing from implicit features. Hybrid guidance provides explicit poses and timestamps as a motion reference, allowing System~0 to focus on adjustments informed by semantic context and physical feedback. Latent action guidance remains better on box flipping (93.33\% vs. 80.00\%).

\paragraph{Position-Force Pretraining.}\label{sec:pretrain_ablation} 
On cross extraction, position-force pretraining increases success from
60\% to 80\% and reduces peak force from 37.55 to 27.93\,N compared with
initialization from the InternVLA-A1.5 action expert. Both policies receive
wrist-wrench feedback and use the same fine-tuning data and schedule
(\reportref{Table}{tab:sys0_cross_extraction}). The improvement in both metrics
shows that position-force pretraining provides a more effective
initialization. Masking wrist-wrench input in the
pretrained policy reduces success to 13.33\%, showing that online contact
feedback remains important after pretraining.

\begingroup
\setlength{\intextsep}{5pt}
\begin{table}[!htbp]
\centering
\caption{\textbf{System~0 pretraining ablation on cross extraction.}}
\label{tab:sys0_cross_extraction}
\small
\begin{tabular}{@{}llrr@{}}
\toprule
Initialization & Force input & Success rate (\%) & Peak force (N) \\
\midrule
InternVLA-A1.5 action expert & On  & 60.00 & 37.55 \\
Position-force pretrained     & Off & 13.33 & 64.82 \\
Position-force pretrained     & On  & 80.00 & 27.93 \\
\bottomrule
\end{tabular}
\end{table}
\endgroup

\paragraph{System~0 Design Ablations.}
We evaluate two variants of System~0 (\reportref{Table}{tab:sys0_design_ablation}). The first omits future wrist-wrench prediction during training while retaining measured wrist wrenches as input. The second removes the metadata token, which encodes guidance age, end-effector pose at observation, and the history sampling interval.

\begin{table}[!htbp]
\centering
\caption{\textbf{System~0 design ablations.} Success rates (\%). Each variant follows the D0 architecture with only the listed modification.}
\label{tab:sys0_design_ablation}
\begingroup\small
\setlength{\tabcolsep}{4pt}
\renewcommand{\arraystretch}{1.14}
\begin{adjustbox}{max width=\linewidth}
\begin{tabular}{@{}lccccc@{}}
\toprule
Variant & \makecell{Cross\\extraction} & \makecell{Box\\flipping}
& \makecell{Whiteboard\\ID} & \makecell{Whiteboard\\OOD}
& \makecell{Test-tube\\insertion} \\
\midrule
D0 & 93.33 & 80.00 & 100.00 & 80.00 & 86.67 \\
w/o wrench prediction & 80.00 & 13.33 & 60.00 & 53.33 & 80.00 \\
w/o metadata token & 100.00 & 80.00 & 93.33 & 73.33 & 26.67 \\
\bottomrule
\end{tabular}
\end{adjustbox}
\endgroup
\end{table}

Jointly predicting future poses and wrist wrenches helps System~0 learn how arm motion and contact forces evolve together. Removing wrench prediction caused the largest drops in box flipping and whiteboard wiping, both of which require sustained force during contact.

The metadata token aligns System~0 refinements with the cached System~1 plan. Removing it largely preserved performance on cross extraction and box flipping, with the largest drop on test-tube insertion. Without observation age, System~0 confuses similar motion phases and produces less precise actions in long-horizon tasks.

\subsection{Simulation Benchmarks}
\label{sec:sys1_sim}

We evaluate the pretrained System~1 as a standalone task policy on three dexterous simulation benchmarks after benchmark-specific adaptation. System~1 operates without System~0 refinement or tactile input. \reportref{Appendix}{app:simulation_details} gives the adaptation and evaluation protocols, including the sensing configurations of the compared baselines.

\subsubsection{DexJoCo}

The eleven-task \texttt{rand-obj} suite of DexJoCo~\citep{wang2026dexjocobenchmarktoolkittaskoriented} includes single-arm and bimanual manipulation with Franka Panda arms and Allegro hands. We fine-tune System~1 on 1,100 demonstrations and evaluate 50 episodes per task.

\begin{table}[!htbp]
\centering
\setlength{\abovecaptionskip}{4pt}
\def\normalsize{\fontsize{9}{10.5}\selectfont}
\caption{
\textbf{DexJoCo success rates (\%)} in the \texttt{rand-obj} setting.
PT: Pinch Tongs; CM: Click Mouse; FG: Fold Glasses; HN: Hammer Nail;
PB: Pick Bucket; WP: Water Plant; UI: Unlock iPad; HA: Hanoi;
AS: Assembly; MW: Microwave; PH: Photograph.
SA: single-arm; BA: bimanual; All: overall.
Where a source omits the SA mean, we compute it from the rounded task scores.
$\dagger$ marks methods that use tactile input.
Among methods without tactile input, bold and underlining indicate
the highest and second-highest distinct success rates, respectively,
including ties.
The light-gray row highlights System~1.
}
\label{tab:dexjoco}

\begingroup
\small
\setlength{\tabcolsep}{2.2pt}
\renewcommand{\arraystretch}{1.15}

\begin{adjustbox}{max width=\linewidth}
\begin{tabular}{@{}l*{14}{c}@{}}
\toprule
& \multicolumn{6}{c}{Single-arm}
& \multicolumn{5}{c}{Bimanual}
& \multicolumn{3}{c}{Mean} \\
\cmidrule(lr){2-7}
\cmidrule(lr){8-12}
\cmidrule(lr){13-15}
Method
& PT & CM & FG & HN & PB & WP
& UI & HA & AS & MW & PH
& SA & BA & All \\
\midrule

DP-T~\citep{wang2026dexjocobenchmarktoolkittaskoriented}
& 6.00 & 38.70 & 11.30 & 58.70 & 55.30 & 60.00
& 0.00 & 8.00 & 1.30 & 42.70 & 28.00
& 38.33 & 16.00 & 28.20 \\

$\pi_{0.5}$~\citep{zhang2026medex}
& 16.00 & 76.00 & 24.00 & 40.00 & \underline{82.00} & 66.00
& 8.00 & 14.00 & \underline{4.00} & \underline{70.00} & 4.00
& 50.67 & 20.00 & 36.70 \\

DECO~\citep{zhang2026medex}
& 46.00 & \underline{90.00} & \underline{50.00}
& \textbf{68.00} & 80.00 & \textbf{88.00}
& \underline{40.00} & 18.00 & 0.00 & 64.00 & \underline{76.00}
& \underline{70.33} & \underline{39.60} & \underline{56.40} \\

$\pi_{0.5}{+}\mathrm{Tac}$\textsuperscript{\ensuremath{\dagger}}~\citep{zhang2026medex}
& 0.00 & 80.00 & 40.00 & 10.00 & 46.00 & 82.00
& 0.00 & 2.00 & 6.00 & 44.00 & 22.00
& 43.00 & 14.80 & 30.20 \\

ME-Dex-1.0\textsuperscript{\ensuremath{\dagger}}~\citep{zhang2026medex}
& 92.00 & 76.00 & 56.00 & 86.00 & 92.00 & 72.00
& 48.00 & 32.00 & 28.00 & 88.00 & 48.00
& 79.00 & 48.80 & 65.30 \\

InternVLA-A1.5
& \underline{56.00} & 62.00 & 46.00
& \underline{60.00} & 78.00 & \underline{70.00}
& 20.00 & \underline{20.00} & \underline{4.00}
& \textbf{86.00} & 52.00
& 62.00 & 36.40 & 50.36 \\

\rowcolor{black!6}
\textbf{System~1}
& \textbf{70.00} & \textbf{92.00} & \textbf{80.00}
& 56.00 & \textbf{86.00} & \textbf{88.00}
& \textbf{56.00} & \textbf{46.00} & \textbf{6.00}
& \underline{70.00} & \textbf{78.00}
& \textbf{78.67} & \textbf{51.20} & \textbf{66.18} \\

\bottomrule
\end{tabular}
\end{adjustbox}

\endgroup
\end{table}

\textbf{System~1 achieves the highest overall success among the compared methods without tactile input}, reaching 66.18\% (\reportref{Table}{tab:dexjoco}). It exceeds DECO~\citep{zhang2026medex}, the strongest non-tactile baseline in the table, by 9.78 percentage points (56.40\%), and InternVLA-A1.5 by 15.82 points (50.36\%). Its advantage therefore extends beyond improvement over the underlying backbone to comparison with a strong dexterous-manipulation baseline. As additional context, System~1 also exceeds the reported 65.30\% of tactile-enabled ME-Dex-1.0~\citep{zhang2026medex}, a comparison involving different observation modalities.

\subsubsection{DexVerse}

We use the official 19-task baseline split of DexVerse~\citep{yao2026dexverse}. We jointly adapt one System~1 policy on 950 demonstrations for 60K optimization steps. InternVLA-A1.5 is adapted on the same demonstrations, and both policies are evaluated under the same protocol, with 50 rollouts per task and the simulator's native success criteria.

System~1 reaches \textbf{53.79\% overall success}, compared with 49.89\% for InternVLA-A1.5 under the matched protocol and 34.0\% for the reported $\pi_{0.5}$ baseline (\reportref{Table}{tab:dexverse}).

\begingroup
\setlength{\intextsep}{4pt}
\begin{table}[!htbp]
\centering
\setlength{\abovecaptionskip}{4pt}
\def\normalsize{\fontsize{9}{10.5}\selectfont}
\caption{\textbf{DexVerse success rates (\%) by task and category.} Each category starts with its mean and task count. Published baseline scores come from \href{https://arxiv.org/html/2607.08751v1\#S4.T3}{Table~3} of the DexVerse paper~\citep{yao2026dexverse}. We adapt both InternVLA-A1.5 and D0-S1 for 60K steps and evaluate each on 50 episodes per task.}
\label{tab:dexverse}
\begingroup\footnotesize
\setlength{\tabcolsep}{5pt}\renewcommand{\arraystretch}{0.92}
\begin{adjustbox}{max width=\linewidth}
\begin{tabular}{@{}lcccccc@{}}\toprule
Task & $\pi_{0.5}$ & OpenVLA & DP3 & DP & A1.5 & D0-S1 \\
\midrule
\textit{Pick-and-Lift mean (7)} & 39.4 & 23.7 & 43.1 & 51.4 & 54.29 & 47.43 \\
BimanualLiftCarton & 100.0 & 60.0 & 90.0 & 94.0 & 100.0 & 100.0 \\
BimanualLiftTray & 84.0 & 72.0 & 56.0 & 60.0 & 88.0 & 76.0 \\
GraspBleach & 10.0 & 6.0 & 32.0 & 10.0 & 2.0 & 10.0 \\
GraspCup & 16.0 & 8.0 & 22.0 & 50.0 & 28.0 & 34.0 \\
GraspKettle & 58.0 & 16.0 & 80.0 & 90.0 & 86.0 & 86.0 \\
GraspPan & 6.0 & 2.0 & 16.0 & 52.0 & 50.0 & 16.0 \\
RetrieveCup & 2.0 & 2.0 & 6.0 & 4.0 & 26.0 & 10.0 \\
\midrule
\textit{Articulated mean (6)} & 35.0 & 25.3 & 33.3 & 23.3 & 50.67 & 65.33 \\
OpenFaucet & 84.0 & 36.0 & 76.0 & 28.0 & 84.0 & 94.0 \\
OpenFlatFolder & 0.0 & 0.0 & 18.0 & 16.0 & 48.0 & 86.0 \\
OpenLaptop & 4.0 & 2.0 & 2.0 & 10.0 & 44.0 & 60.0 \\
OpenStapler & 86.0 & 92.0 & 84.0 & 86.0 & 84.0 & 90.0 \\
SlideUtilityKnife & 0.0 & 0.0 & 0.0 & 0.0 & 8.0 & 4.0 \\
SqueezeScissors & 36.0 & 22.0 & 20.0 & 0.0 & 36.0 & 58.0 \\
\midrule
\textit{Tool Use mean (3)} & 26.0 & 14.7 & 34.7 & 21.3 & 58.00 & 63.33 \\
FunctionalHammerStrike & 22.0 & 18.0 & 26.0 & 0.0 & 68.0 & 80.0 \\
FunctionalPourCan & 4.0 & 10.0 & 14.0 & 38.0 & 72.0 & 82.0 \\
FunctionalPourMug & 52.0 & 16.0 & 64.0 & 26.0 & 34.0 & 28.0 \\
\midrule
\textit{Precision mean (3)} & 29.3 & 2.7 & 12.0 & 12.0 & 30.00 & 36.00 \\
InsertPen & 6.0 & 0.0 & 8.0 & 0.0 & 16.0 & 36.0 \\
PushSmallSphereObstacleSlope & 82.0 & 8.0 & 28.0 & 36.0 & 74.0 & 72.0 \\
PushT & 0.0 & 0.0 & 0.0 & 0.0 & 0.0 & 0.0 \\
\midrule
Overall (19 tasks) & 34.0 & 19.0 & 34.0 & 32.0 & 49.89 & 53.79 \\
\bottomrule
\end{tabular}\end{adjustbox}\endgroup
\par\begin{minipage}{\linewidth}\footnotesize
Category means weight tasks equally. Overall rates reproduce the published aggregates for $\pi_{0.5}$~\citep{black2025pi05}, OpenVLA~\citep{kim24openvla}, DP3~\citep{Ze2024DP3}, and DP~\citep{chi2023diffusionpolicy}. The in-house totals are $474/950$ for A1.5 and $511/950$ for D0-S1. RetrieveCup is named RemoveCupFromRack in the evaluation release.
\end{minipage}
\end{table}
\endgroup

\subsubsection{Bench2Dex}

Bench2Dex~\citep{yang2026bench2dex} covers 26 task--embodiment configurations across 12 hands and four evaluation conditions. We adapt a separate policy for each configuration and evaluate 50 episodes per configuration and condition. \reportref{Appendix}{sec:bench2dex} describes the matched InternVLA-A1.5 comparison and the original protocols used by the leaderboard baselines.

\begin{table}[!htbp]
\centering
\caption{\textbf{Selected Bench2Dex comparisons (\%).} InternVLA-A1.5 and System~1 use task-specific VLA policies adapted for 10K steps.}
\label{tab:bench2dex}
\begingroup\small
\setlength{\tabcolsep}{4pt}\renewcommand{\arraystretch}{1.16}
\begin{adjustbox}{max width=\linewidth}
\begin{tabular}{@{}lccccccc@{}}\toprule
Method & Tactile & None & Equi. & Inv. & Full & \textbf{SR} & LSCR \\
\midrule
ACT~{\color{blue}\citep{zhao2023learning}} & No & 29.3 & 15.5 & 14.8 & 12.8 & 18.1 & 34.9 \\
DP~{\color{blue}\citep{chi2023diffusionpolicy}} & No & 8.9 & 3.0 & 3.2 & 3.4 & 4.6 & 18.3 \\
$\pi_{0.5}$~{\color{blue}\citep{black2025pi05}} & No & 35.2 & 21.2 & 26.8 & 26.2 & 27.4 & 44.7 \\
GR00T N1.5~{\color{blue}\citep{nvidia2025grootn15}} & No & 38.0 & 16.3 & 24.3 & 20.8 & 24.9 & 45.2 \\
GR00T N1.5~{\color{blue}\citep{nvidia2025grootn15}} & Yes & 38.5 & 17.2 & 23.3 & 22.8 & 25.5 & 46.5 \\
GR00T N1.7~{\color{blue}\citep{nvidia2026grootn17}} & No & 39.4 & 13.2 & 28.5 & 27.9 & 27.2 & 45.5 \\
GR00T N1.7~{\color{blue}\citep{nvidia2026grootn17}} & Yes & 44.2 & 14.5 & 30.7 & 29.2 & 29.7 & 48.4 \\
\midrule
InternVLA-A1.5 & No & 8.8 & 7.0 & 7.2 & 7.8 & 7.7 & 27.8 \\
\textbf{System~1} & No & 36.9 & 30.2 & 35.1 & 32.3 & 33.6 & 53.8 \\
\bottomrule\end{tabular}\end{adjustbox}\endgroup
\par\smallskip\begin{minipage}{\linewidth}\footnotesize
Tactile denotes simulated tactile input. SR and LSCR average over tasks
and all four channels. ACT, DP, $\pi_{0.5}$, and GR00T N1.5/N1.7
scores are from the November 5, 2026 snapshot of the official Bench2Dex
leaderboard~\citep{bench2dex2026leaderboard}, with their original evaluation protocols.
Full-only entries using different rollout budgets are excluded.
We fine-tuned and evaluated InternVLA-A1.5 and System~1 under the matched
protocol described in \reportref{Appendix}{sec:bench2dex}.
\end{minipage}
\end{table}

System~1 leads in all three perturbation conditions and achieves the highest overall stable success rate (\reportref{Table}{tab:bench2dex}). Its stable success is \textbf{33.6\%} and its latched stage completion rate is \textbf{53.8\%}, compared with 27.4\% and 44.7\% for $\pi_{0.5}$. Together, these benchmark results establish System~1 as a capable task-level backbone for the full-system experiments.

%% file: sections/d0r_07_related.tex
\section{Related Work}
\label{sec:related}
\paragraph{Vision--language--action policies.}
\label{sec:related_foundation}
RT-2 and OpenVLA transfer vision--language representations to robot control through action tokens~\citep{zitkovich2023rt2, kim24openvla}. Octo, $\pi_0$, and $\pi_{0.5}$ generate continuous actions using diffusion or flow matching~\citep{octo_2023, black2025pi0, black2025pi05}. InternVLA-M1 uses spatial grounding to guide action~\citep{chen2025internvlam1}. InternVLA-A1.5 combines a VLM, latent foresight supervision, and a continuous action expert~\citep{internvla_a15}. We build on A1.5 for task-level arm--hand prediction and use a separate interaction policy to update arm motion from contact measurements.

\paragraph{Cross-embodiment data and physical interaction.}
UniDex studies action representations shared across dexterous embodiments~\citep{zhang2026unidex}. EgoDex annotates hand poses in egocentric video, and EgoMimic and EgoVerse study transfer from human demonstrations to robots~\citep{hoque2026egodex, kareer2024egomimicscalingimitationlearning, punamiya2026egoverse}. DexUMI uses a hand-mounted interface for demonstration collection, while ForceMimic pairs motion and force in handheld recordings~\citep{xu2025dexumi, liu2025forcemimic}. In SageVLA-D0, human and robot trajectories supervise task-level motion. A separate recording stream supplies measured wrist feedback and local motion targets.

\paragraph{Planning interfaces and reactive control.}
SayCan links language-model plans to learned affordances, and RT-H uses language-conditioned motions as intermediate representations~\citep{ichter2023do, rth2024arxiv}. RT-Trajectory and HAMSTER condition on spatial traces, while MimicPlay learns latent plans from human play~\citep{gu2023rttrajectory, li2025hamsterhierarchicalactionmodels, wang2023mimicplay}. For contact-rich execution, RDP uses rapid tactile feedback, ImplicitRDP combines asynchronous visual and force inputs, and ForceVLA integrates wrist feedback into a VLA~\citep{xue2025reactive, chen2026implicitrdp, yu2025forcevla}. Force Policy uses a high-frequency local policy to estimate an interaction frame for hybrid force--position control~\citep{fang2026forcepolicy}. FP2 preserves task-level action generation in a robotic foundation model and adds a high-frequency force-control policy conditioned on model context and physical feedback~\citep{fang2026fp2}. SageVLA-D0 passes both VLM context and a time-indexed arm trajectory to the refinement policy. \reportref{Section}{sec:interface_ablation} compares that interface with semantic and latent action guidance.

%% file: sections/d0r_08_discussion.tex
\section{Discussion and Limitations}
\label{sec:limitations}
\noindent\textbf{Position-force pretraining accelerates System~0 adaptation.} In our standalone rod-extraction experiment, System~0 reached a comparable pose prediction loss in fewer fine-tuning steps when initialized from position-force pretraining than when initialized from the InternVLA-A1.5 action expert (\reportref{Figure}{fig:d0_s0_training_curves}). The difference was most apparent early in training, suggesting that pretraining gives the interaction policy a useful starting point for learning task-specific arm motion.

\begin{figure}[!htbp]
\centering
\includegraphics[width=\linewidth]{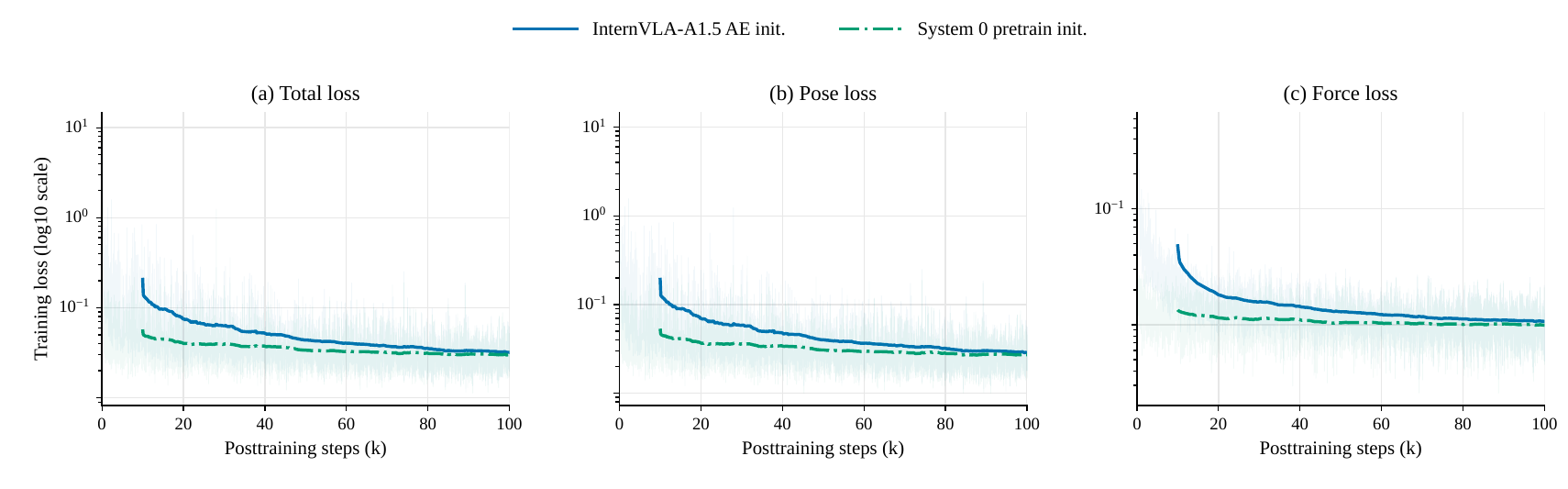}
\caption{\textbf{System~0 post-training on rod extraction.} Total, pose, and wrist-wrench losses over 100K steps for initialization from the InternVLA-A1.5 action expert or from position-force pretraining. Faint lines show logged batch losses and bold lines show 10K-step trailing means. The vertical axes are logarithmic.}
\label{fig:d0_s0_training_curves}
\end{figure}

\noindent\textbf{Execution at higher refinement rates.}
System~0 can run at up to 60\,Hz alongside System~1 and up to 100\,Hz on
its own. At higher update rates, we observed that the arm sometimes
advanced slowly or remained nearly stationary. In the four-task
frequency ablation (\reportref{Figure}{fig:inference_frequency}), mean success
decreased from 87.50\% at 40\,Hz to 74.17\% at 60\,Hz.

%% file: sections/d0r_09_conclusion.tex
\section{Conclusion}
\label{sec:conclusion}
SageVLA-D0 couples task-level arm--hand planning with local arm adjustments as contact conditions change. System~1 plans coordinated arm and hand actions at 10\,Hz. Between planning updates, the hand follows that plan while System~0 refines arm motion at 40\,Hz using fresh end-effector pose and wrist-wrench measurements. During both position-force pretraining and deployment, System~0 interprets this feedback in the context of System~1's cached vision--language features and time-indexed arm trajectory. Across seven settings spanning six real-world tasks, adding System~0 to the same task policy increased mean success from 45.71\% to 85.71\%. In the four-task guidance study, the explicit arm trajectory yielded higher mean success than latent action guidance. On cross extraction, with force feedback enabled in both conditions, position-force pretraining increased success from 60\% to 80\% and reduced peak force from 37.55 to 27.93\,N.

%% file: sections/d0r_10_architecture.tex
\section{Training Details}
\label{app:implementation}
\subsection{System 1 Pretraining}
We train on 64 NVIDIA A800 80\,GB GPUs with four examples per GPU (global batch size 256). AdamW uses $\beta=(0.9,0.95)$, $\epsilon=10^{-8}$, and weight decay 0.01. We increase the learning rate to $5\times10^{-5}$ over 2,000 updates and then hold it constant. The 600K-update budget includes updates across all resumed runs.

\subsection{System 0 Pretraining}
\label{app:sys0_pretraining}
System~0 inherits the backbone and flow-time projections of the System~1 action expert. We initialize its numeric heads, metadata modules, and trajectory and history encoders separately. The two encoders have width 256. Every fourth backbone layer attends to their features, starting at the fourth layer.

We train for a budget of 200K updates on eight GPUs with a global batch size of 48. AdamW uses weight decay 0.01. After 1,000 warmup updates to $10^{-4}$, the learning rate follows a cosine schedule down to $5\times10^{-6}$. We clip the gradient norm at 1 and maintain an exponential moving average of the weights with decay 0.99. The Gaussian noise used for flow matching has standard deviation 0.5.

\subsection{Task-Specific Post-Training Settings}
For each real-world task, we fine-tune System~1 for 60K updates with a global batch size of 48. The learning rate reaches $5\times10^{-5}$ after 2,000 warmup updates and then decays to $5\times10^{-6}$. We fine-tune System~0 for 20K updates with a peak learning rate of $10^{-4}$.

%% file: sections/d0r_11_hardware.tex
\section{Real-World Task Setups and Success Criteria}
\label{app:realworld_protocol}\label{app:hardware_criteria}

\begin{table}[!htbp]
\centering\small
\caption{\textbf{Shared real-world evaluation settings.}}
\label{tab:ref_protocol}
\renewcommand{\arraystretch}{1.18}
\begin{tabularx}{\linewidth}{@{}p{.26\linewidth}X@{}}
\toprule
Field & Setting \\
\midrule
Arm and hands & 7-DoF arm in position control, with the 6-DoF Revo 2 or 20-DoF WUJI 1. \\
Observations & One wrist-mounted RealSense D435 and two third-person D455 cameras. The wrist sensor measures three force and three torque components. \\
Policy hardware & One NVIDIA RTX 5090 GPU. \\
Demonstrations & 150 per task for each method. For extraction, deep-hole insertion, wiping, and flipping, 50 demonstrations were collected per training setting. \\
Trials and aggregation & 15 trials per evaluation setting. Mean success gives equal weight to all seven settings. \\
Failure conditions & End-effector force magnitude exceeds 50\,N, or the robot remains stuck in the same stage for over 30\,s. \\
\bottomrule
\end{tabularx}
\end{table}

\begin{figure}[!tbp]
\centering
\includegraphics[width=\linewidth,height=.90\textheight,keepaspectratio]{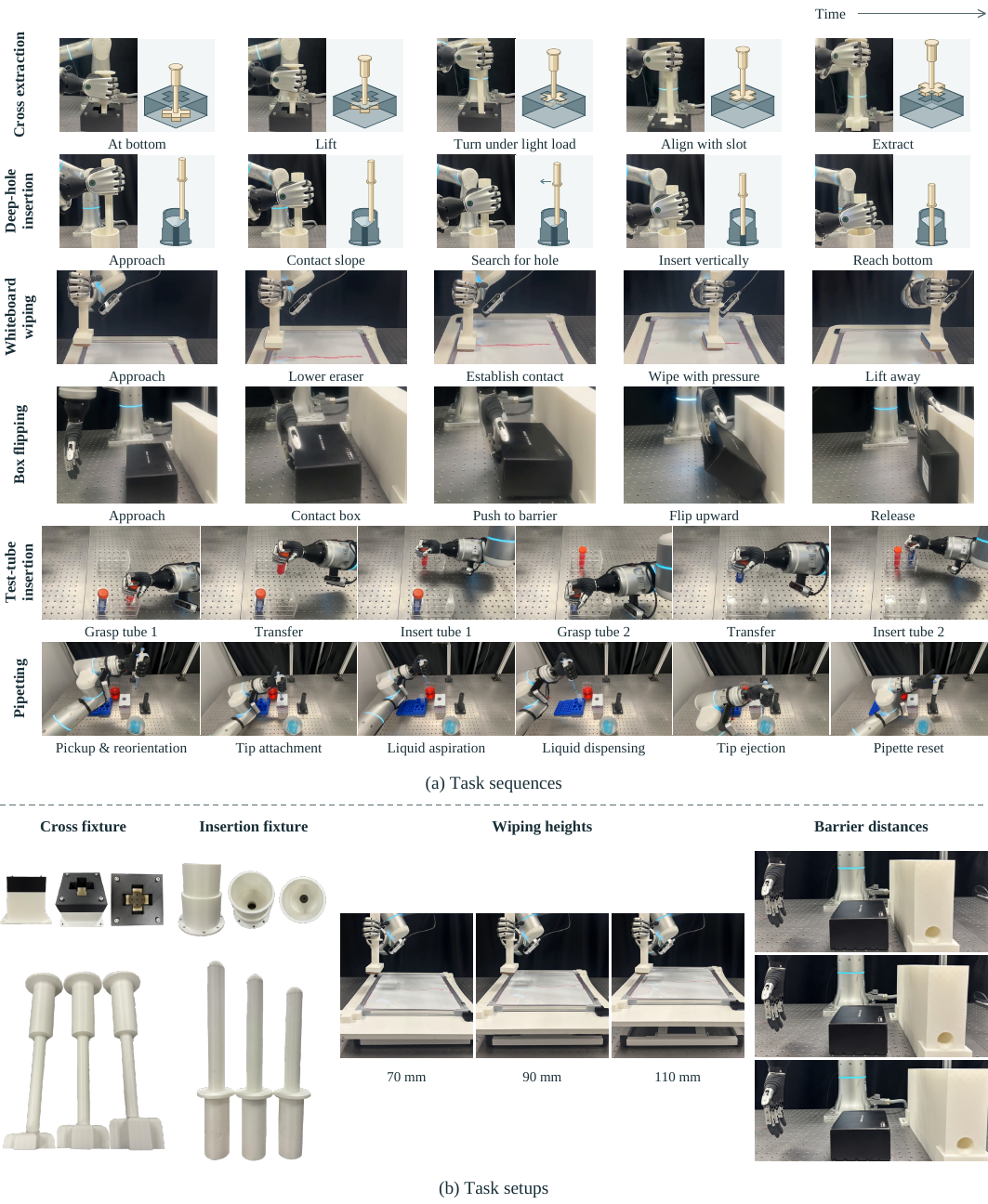}
\caption{\textbf{Real-world task sequences and fixtures.} (a) Task stages, with cutaways of occluded
contacts during extraction and insertion. (b) Fixtures, rods, wiping heights, and box-to-barrier
distances.}
\label{fig:ref_tasks}
\end{figure}

\reportref{Figure}{fig:ref_tasks} shows the task sequences and fixtures. Across all six tasks, a trial is considered successful only if it satisfies the task-specific success criteria described below without triggering either failure condition: the end-effector force magnitude exceeds 50\,N, or the robot becomes stuck and remains stationary within a single task stage for more than 30\,s.

The extraction and insertion fixtures are 3D-printed and occlude the points of contact. Their tools have a grip and stem ending in a slider or rod. The cutaways in \reportref[(a)]{Figure}{fig:ref_tasks} show these hidden interfaces.

\paragraph{Cross extraction.} The robot extracts a cross-shaped slider through a matching overhead slot. The three handles have the same overall length, with different slider thicknesses and stem lengths that change the wrist height at first contact with the underside of the top plate. The robot lifts the initially misaligned slider, reduces the upward load at plate contact, and rotates under light contact until a drop in resistance signals alignment. Success requires completely removing the slider. Typical failures include exceeding the force limit while pulling and over-rotating past alignment.

\paragraph{Deep-hole insertion.} The robot inserts a rod into a blind hole surrounded by a sloped guide. The three interchangeable rods measure 260, 280, and 300\,mm in length and share the same diameter, which matches the hole. Starting above a randomized point within the fixture, the robot contacts the guide and searches for the opening. A drop in resistance signals entry, and the robot advances vertically until the rod reaches the bottom, which is the success criterion. Typical failures include excessive loading on the slope, jamming during insertion, and stopping a shorter rod at a height learned from longer-rod demonstrations.

\paragraph{Whiteboard wiping.} The robot lowers an eraser onto a whiteboard whose height above the table is adjustable, sweeps, and lifts away, testing sustained force regulation. It must maintain sufficient normal force for erasure without stalling lateral motion. Success requires erasing all marks from the whiteboard. Demonstrations are collected at board heights of 70, 90, and 110\,mm. The OOD evaluation in \reportref{Table}{tab:realworld_main} uses unseen heights of 100\,mm (interpolation) and 50 or 130\,mm (extrapolation). Typical failures include sweeping above lower boards without contact or excessive normal loading on higher boards that stalls motion.

\paragraph{Box flipping.} The setup uses three initial box placements, with a 20\,mm increment in distance from the barrier between successive placements. This varies contact timing while the initial hand pose stays fixed. The robot pushes the box against the barrier and rotates it upward while maintaining support. Success requires flipping the box by $90^\circ$. Typical failures include losing contact during rotation or wedging the box against the barrier by continuing to push forward after contact.

\paragraph{Test-tube insertion.} The robot transfers two test tubes from a source rack into assigned holes of a target rack, testing contact-guided corrections when a tube meets the hole rim. Success requires inserting each of the two differently colored tubes into its assigned hole. During demonstration collection, varied insertion misalignments and corrective tilting motions are introduced to expose the policy to both contact onset and recovery. Typical failures occur when an uncompensated tube catches on the rack rim and jams.

\paragraph{Pipetting.} The robot transfers liquid from a beaker to a centrifuge tube across six subtasks: pickup and reorientation, tip attachment, liquid aspiration, liquid dispensing, tip ejection, and pipette reset. Tip attachment is the primary force-sensitive stage, requiring controlled downward pressure to seat the tip securely. Success requires completing all six subtasks in the stated order. Typical failures include an unseated or misaligned tip during attachment.

\begin{table}[!htbp]
\centering\small
\caption{\textbf{Task completion criteria} for the six tasks illustrated in
\reportref{Figure}{fig:ref_tasks}. The force and stall limits in
\reportref{Table}{tab:ref_protocol} apply to every task.}
\label{tab:ref_criteria}
\renewcommand{\arraystretch}{1.12}
\begin{tabularx}{\linewidth}{@{}lX@{}}
\toprule
Task & Successful completion \\
\midrule
Cross extraction & Completely remove the cross-shaped slider through the overhead slot. \\
Deep-hole insertion & Advance the rod to the bottom of the blind hole. \\
Whiteboard wiping & Erase all marks from the whiteboard. \\
Box flipping & Flip the box by $90^\circ$. \\
Test-tube insertion & Place both differently colored tubes in their assigned rack holes. \\
Pipetting & Complete pickup and reorientation, tip attachment, aspiration, dispensing, tip ejection, and pipette reset, in order. \\
\bottomrule
\end{tabularx}
\end{table}

%% file: sections/d0r_12_simulation.tex
\section{Simulation Setup and Evaluation}
\label{app:simulation_details}\label{app:sys1_benchmarks}
\begin{table}[!htbp]
\centering
\caption{\textbf{System~1 adaptation and evaluation protocols.} Loss weights are ordered as action flow matching, video foresight, and robot FAST-token prediction.}
\label{tab:sys1_benchmark_protocols}
\begingroup\small\setlength{\tabcolsep}{4pt}\renewcommand{\arraystretch}{1.16}
\begin{tabularx}{\linewidth}{@{}lXXXXX@{}}
\toprule
Benchmark & Updates & State & Loss weights & Policy & Evaluation \\
\midrule
DexJoCo & 200K & Continuous & 1:1:1 & Multitask, 11 tasks & 550 episodes \\
DexVerse & 60K & Text & 1:1:0.1 & Multitask, 19 tasks & 950 episodes \\
Bench2Dex & 10K per task & Text & 1:1:0.1 & Task-specific, 26 settings & 5,200 episodes \\
\bottomrule
\end{tabularx}\endgroup
\end{table}
\subsection{DexJoCo}
\label{sec:dexjoco}
\paragraph{Setup.}
We use the eleven \texttt{rand-obj} tasks from DexJoCo~\citep{wang2026dexjocobenchmarktoolkittaskoriented}. Six use a single Franka Panda arm with an Allegro hand and five use a bimanual setup. Object placement and table height vary across trials in MuJoCo. We adapt one policy using 100 demonstrations per task. The policy takes scene and wrist RGB images, a language instruction, and robot state as input and predicts end-effector and hand-joint commands.

\paragraph{Evaluation.}
We evaluate the final checkpoint on 50 episodes per task. We apply the same protocol to the in-house InternVLA-A1.5 baseline and give each task equal weight in the reported means.

\subsection{DexVerse}
\label{sec:dexverse}
\paragraph{Setup.}
We use the 19-task baseline split of DexVerse~\citep{yao2026dexverse} in Isaac Lab. It includes seven pick-and-lift tasks, six articulated-object tasks, three tool-use tasks, and three precision tasks. We adapt one policy for the floating Shadow hand using 50 demonstrations per task. The policy uses scene and wrist RGB images and text-encoded state. We adapt both System~1 and the in-house InternVLA-A1.5 baseline for 60K steps using the same 950 demonstrations.

\paragraph{Evaluation.}
We run 50 episodes per task and score each episode using the environment's success criterion. Each episode ends within 1,000 steps or at the environment limit, whichever comes first. The reported baselines use proprioception for DP, point clouds and state for DP3, RGB and language for $\pi_{0.5}$, and additional state for OpenVLA.

\subsection{Bench2Dex}
\label{sec:bench2dex}
\paragraph{Setup.}
Bench2Dex~\citep{yang2026bench2dex} covers 26 task--embodiment settings across 12 dexterous hands. For each setting, we adapt System~1 and InternVLA-A1.5 separately for 10K steps on the same 100 demonstrations. Both policies use stereo and wrist RGB images and joint state, and execute ten joint-position targets before replanning. The baseline starts from the official A1.5-base checkpoint~\citep{internvla_a15}.

\paragraph{Evaluation.}
We evaluate four conditions: no perturbation (None), equivariance perturbations (Equi.), invariance perturbations (Inv.), and both perturbations (Full). Each policy runs 50 episodes per setting and condition. The two policies use matched initial states and a time budget of 1.5 times the expert trajectory duration. Stable success rate (SR) counts an episode as successful when the terminal condition holds for the required duration. Latched stage completion rate (LSCR) credits intermediate stages once their prerequisites have been met. \reportref{Table}{tab:bench2dex} reports both metrics, with equal weight given to each setting and condition. Published baselines follow their original sensing and adaptation protocols.

%% file: sections/d0r_curation_rules.tex
\section{Data Curation Rules}
\label{app:robomind2_curation}
We configure arm checks separately for each side and chassis checks separately for commands and observations. Rules and thresholds are source-specific.

\begingroup
\footnotesize
\setlength{\tabcolsep}{4pt}
\begin{xltabular}{\linewidth}{@{}>{\raggedright\arraybackslash}p{.29\linewidth}>{\raggedright\arraybackslash}Xl@{}}
\caption{\textbf{Data filtering rules.}}\label{tab:robomind2_curation}\\
\toprule
Check & Illustrative example & Default action \\
\midrule
\endfirsthead
\multicolumn{3}{@{}l}{Table~\thetable\ (continued)}\\
\toprule
Check & Illustrative example & Default action \\
\midrule
\endhead
\bottomrule
\endfoot
\multicolumn{3}{@{}l}{\textbf{Structural checks} (1 rule)} \\*
Required camera views & One of the three required camera views is missing. & Drop episode \\
\addlinespace[2pt]
\multicolumn{3}{@{}l}{\textbf{Motion checks} (4 rules)} \\*
Gripper transition & The gripper closes. Keep the five frames on either side. & Protect frames \\
Stationary segment at either boundary & The arms and grippers stay still for the first 0.6 s, and the guard signals stay constant. & Trim frames \\
Low variance in every joint & All joint positions stay nearly constant throughout the episode. & Drop episode \\
\addlinespace[2pt]
\multicolumn{3}{@{}l}{\textbf{Signal checks} (30 rules)} \\*
Zero joint positions & All left-arm joint readings drop to zero for 0.2 s. & Remove frames \\
Zero joint commands & All right-arm joint commands stay at zero for 0.2 s. & Remove frames \\
Flat joint positions as commands vary & The left-arm joint readings stay fixed while the commands change. & Drop episode \\
Spike in joint position & One joint reading jumps and returns to its previous value. & Remove frames \\
Spike in joint command & One joint command spikes for a single frame during a smooth reach. & Remove frames \\
State--action timing or direction mismatch & The joints move 13 frames after each command. & Drop episode \\
Zero end-effector position & All three measured wrist coordinates read zero for 0.2 s. & Remove frames \\
Flat wrist position as joints move & The wrist position reading stays fixed while the joints move. & Drop episode \\
Zero end-effector command & All three wrist target coordinates stay at zero for 0.2 s. & Remove frames \\
Flat wrist target as joint commands vary & The wrist target stays fixed while the joint targets change. & Drop episode \\
Zero chassis translation & All three chassis position coordinates read zero for 0.2 s. & Report \& human label \\
Zero chassis twist & All linear and angular velocity channels read zero for 0.2 s. & Report \& human label \\
Constant nonzero chassis twist as pose varies & The chassis moves 0.3 m while its recorded velocity stays at the same nonzero value for 12 s. & Report \& human label \\
Zero full chassis pose & All seven pose values, including the quaternion, read zero for 0.2 s. & Report \& human label \\
Zero chassis twist for the full episode & Every frame reports zero linear and angular velocity. & Report \& human label \\
\addlinespace[2pt]
\multicolumn{3}{@{}l}{\textbf{Visual checks} (2 rules)} \\*
Black frame in a required view & A wrist-camera frame has 99\% dark pixels. & Remove frames \\
Video decoding failure & The decoder cannot read a frame from a required camera. & Remove frames \\
\end{xltabular}
\endgroup